\documentclass[10pt,twocolumn,letterpaper]{article}

\usepackage[pagenumbers]{cvpr}
\usepackage{microtype}
\usepackage{amsmath,amssymb,bm}
\usepackage{graphicx}
\usepackage{booktabs,multirow,array}
\usepackage{etoolbox}
\usepackage{xcolor}
\definecolor{arbInk}{HTML}{1E2329}
\definecolor{arbGray}{HTML}{6E7680}
\definecolor{arbRule}{HTML}{C9CDD2}
\definecolor{arbPanel}{HTML}{F4F5F6}
\definecolor{arbNavy}{HTML}{2B4C6F}   %
\definecolor{arbClay}{HTML}{A9573A}   %
\definecolor{arbPine}{HTML}{2C6B5F}   %
\definecolor{arbBrick}{HTML}{9A2E2E}  %
\definecolor{arbOchre}{HTML}{8C6A1F}  %
\definecolor{arbPlum}{HTML}{6A4A78}   %

\newcommand{\sota}[1]{\textbf{#1}}
\newcommand{\second}[1]{\underline{#1}}

\newcommand{\cur}{\mathrm{cur}}
\newcommand{\pri}{\mathrm{pri}}
\newcommand{\ctx}{\mathrm{ctx}}
\newcommand{\Read}{\mathrm{Read}}
\newcommand{\CE}{\mathrm{CE}}
\newcommand{\BCE}{\mathrm{BCE}}
\DeclareMathOperator{\softmax}{softmax}
\DeclareMathOperator{\softplus}{softplus}
\renewcommand{\paragraph}[1]{\vspace{.5em}\noindent\textbf{#1}}
\usepackage{placeins}

\definecolor{cvprblue}{HTML}{2B4C6F}%
\usepackage[pagebackref,breaklinks,colorlinks,allcolors=cvprblue]{hyperref}

\title{ARBITER: Keep What Persists, Catch What Changes\\in Longitudinal Radiology Report Generation}
\author{
Tao Yang$^{1}$\quad Zhenghao Li$^{2}$\quad Jingjing Wei$^{3}$\quad Linchao He$^{1,4}$\quad Nan Zhou$^{1}$\quad Yi Zhang$^{5}$\quad Hu Chen$^{1,\dagger}$\\[0.5em]
{\normalsize $^{1}$College of Computer Science\quad $^{2}$Independent Researcher\quad $^{3}$College of Electronics and Information Engineering}\\
{\normalsize $^{4}$National Key Laboratory of Fundamental Science on Synthetic Vision\quad $^{5}$School of Cyber Science and Engineering}\\
{\normalsize $^{1,3\text{--}5}$Sichuan University, Chengdu, China}\\[0.3em]
{\small $^{\dagger}$Corresponding author: \texttt{huchen@scu.edu.cn}}
}

\makeatletter
\apptocmd{\@maketitle}{{\centering
\captionsetup{hypcap=false}
\includegraphics[width=\linewidth]{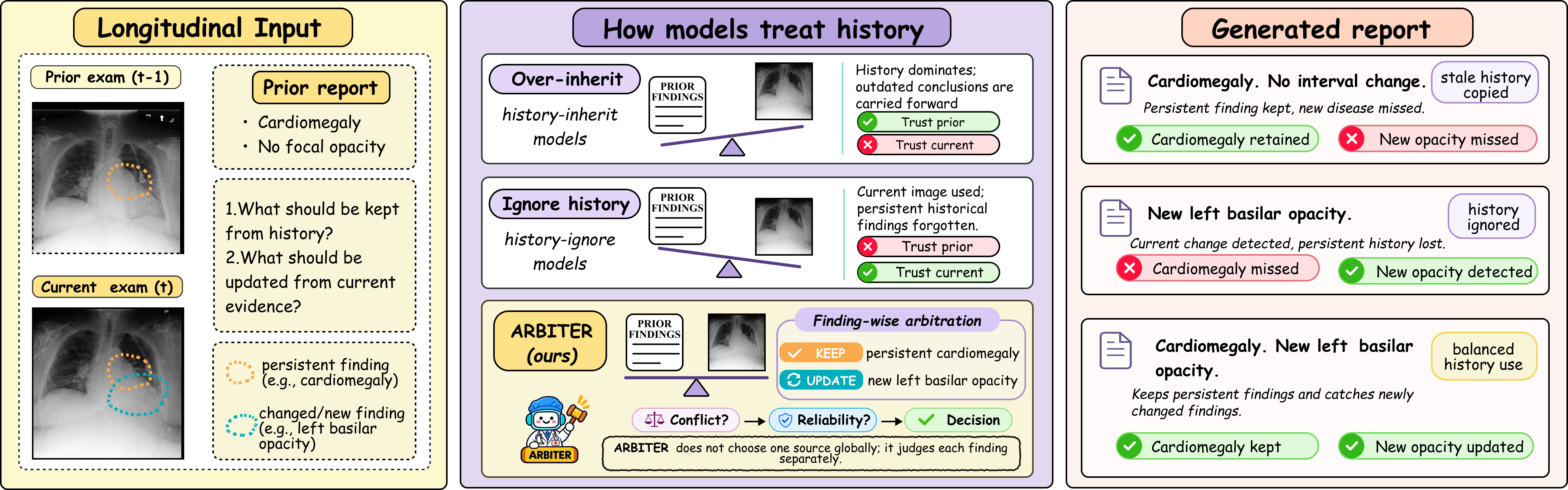}
\captionof{figure}{\textbf{History is neither noise nor the answer.} Left: the prior report of the same patient records cardiomegaly and no focal opacity; the current exam shows persistent cardiomegaly and a new left basilar opacity. Middle and right: a history-inheriting model (top) trusts the prior over the current evidence, keeping cardiomegaly but missing the new opacity; a history-ignoring model (middle) reads only the current image, detecting the new opacity but dropping the persistent cardiomegaly. ARBITER (bottom) asks, for each finding separately, whether the prior and current evidence \emph{conflict} and whether the current evidence is \emph{reliable}, keeping cardiomegaly and updating the new opacity.}
\label{fig:teaser}\par\vspace{0.6em}}
}{}{}
\makeatother

\begin{document}
\maketitle
\addtocontents{toc}{\protect\setcounter{tocdepth}{-10}}

\begin{abstract}
Longitudinal radiology report generation conditions the current report on prior examinations, yet how much each prior statement should be trusted is usually left to implicit feature fusion, and aggregate metrics cannot tell whether the history is used or merely copied: on a longitudinal test set, copying the prior report outperforms most longitudinal methods. We introduce counterfactual history interventions at the exam$\times$finding level (keep, remove, or swap in another patient's history) and uncover two opposite failure modes: models either ignore the history and lose persistent findings, or inherit it and lose up to 21.0 points on findings that changed. We therefore treat the history as a set of clinical hypotheses to be re-examined finding by finding and propose ARBITER. Shared clinical queries map the prior report and the current image onto a common four-state vocabulary; the predicted conflict decides \emph{whether} a prior statement is revisited and the relative reliability of the current observation decides \emph{how far}, and their product forms a bounded, per-finding update gain. Anatomical region-comparison evidence enters the decoder through the same conflict gate. ARBITER achieves the best clinical efficacy and GREEN on MIMIC-CXR and Longitudinal-MIMIC, and the highest accuracy on changed findings while preserving persistent ones. Code is available at \url{https://github.com/yangtaowillv/ARBITER}.
\end{abstract}

\section{Introduction}
\label{sec:intro}
When writing a follow-up report, radiologists treat the prior report as a set of statements to be verified: cardiomegaly may persist, a pleural effusion may have resolved, and a new opacity may have appeared. Longitudinal radiology report generation (LRRG) aims to reproduce this process, and recent work strengthens history modeling via temporal pre-training~\cite{bannur2023biovilt,wang2024hergen}, disease-wise differences~\cite{yun2025diffrrg}, multi-scale difference residuals~\cite{song2025ddatr}, optimal-transport change prompts~\cite{liu2026biotprompt}, analogical reasoning~\cite{gao2026mare}, and iterative mutual refinement~\cite{dong2026tim}. A basic question, however, is rarely tested directly: \emph{to what extent, and in what way, do these models actually use the history?} Aggregate metrics cannot answer it, because most findings do not change between consecutive exams. On the Longitudinal-MIMIC test set, simply returning the prior report yields a CheXbert micro-F1 of 51.5\%, higher than most longitudinal methods (\cref{tab:main}); a higher score may reflect sound use of the history or plain copying.

We therefore design a counterfactual history-dependence diagnosis on exam$\times$finding units: the same model receives the original history, no history, or the history of another patient, and we separate stable findings from changed (new or resolved) ones. The diagnosis reveals two opposite failure modes (\cref{fig:teaser}, \cref{tab:diag}). \emph{History ignoring}: HERGen and BiOTPrompt behave almost identically with and without history, and their accuracy on persistent positive findings stays below 48\%. \emph{History inheriting}: HC-LLM, DDaTR, Diff-RRG, MARE, and TIM gain on stable findings but lose 7.8--21.0 points on changed ones, and after a history swap up to about 60\% of decidable units follow the donor's history.

Both failures share one root: the history enters as a whole, its influence is set implicitly by feature fusion, and the model never asks, per finding, whether a prior statement still holds in the current image. Weak fusion drops persistent positives; strong fusion carries forward findings that have changed. Existing methods operate on visual features, progression labels, or generated text~\cite{yun2025diffrrg,song2025ddatr,dong2026tim}; they do not compare prior statements and current evidence, item by item, in a shared clinical vocabulary before decoding. We argue that the history is neither noise to be ignored nor an answer to be copied, but a set of clinical hypotheses to be arbitrated: whether to keep or revise should be decided per finding, depending both on whether prior and current evidence conflict and on whether the current observation is reliable.

Building on this view, we propose ARBITER (\cref{fig:overview}). Shared clinical queries read per-finding representations from the prior report and from current visual features, and a shared classifier supervised with four states (positive, negative, uncertain, not mentioned) places both in the same vocabulary. The predicted conflict yields a soft re-evaluation gate, the relative reliability of the current observation sets the revision magnitude, and their product is a bounded update gain that interpolates between prior state and current observation. Ignoring and inheriting are the two extremes in which this gain is fixed at either end; ARBITER lets it vary per finding with conflict and evidence strength. A soft anatomical router further aligns the two exams region by region, and the resulting comparison evidence reaches the decoder through the same queries and conflict gate.

On MIMIC-CXR and Longitudinal-MIMIC, ARBITER attains the highest clinical-efficacy P/R/F1, BLEU-2--4, ROUGE-L, and GREEN among all compared methods; under the unified diagnosis it reaches the highest accuracy on changed findings (56.7\%) while retaining persistent findings far better than history-ignoring models. Our contributions are:
\textbf{(1) Diagnosis.} A counterfactual history-dependence protocol showing that existing models oscillate between history ignoring and history inheriting, which aggregate metrics cannot distinguish.
\textbf{(2) Method.} ARBITER, which casts history use as per-finding arbitration with a factorized update gain that separately models conflict and relative reliability, and links anatomical comparison evidence through the same conflict gate.
\textbf{(3) Evidence.} State-of-the-art clinical efficacy, main NLG metrics, and GREEN on both datasets, with a better balance between retention and change detection.

\section{Related Work}
\label{sec:related}
\paragraph{Radiology report generation.} Early methods model image--text correspondence with memory-driven Transformers~\cite{chen2020generating} and cross-modal memory~\cite{chen2021cross}; later work adds knowledge injection~\cite{huang2023kiut,hou2025radar}, memory alignment~\cite{shen2024automatic}, instance-level expert knowledge~\cite{bu2024instance}, normal/abnormal-disentangled knowledge graphs~\cite{liang2024divide}, multi-objective preference optimization~\cite{xiao2025radiology}, domain lexicons and retrieval~\cite{zhang2025semantic}, diagnostic prompts~\cite{jin2024promptmrg}, region guidance~\cite{tanida2023interactive}, frozen LLMs~\cite{wang2023r2gengpt}, and auxiliary patient data~\cite{nicolson2025impact}. These methods target single exams; when priors are used at all, they are usually concatenated as extra context.

\paragraph{Longitudinal history modeling and fusion.} BioViL-T~\cite{bannur2023biovilt} learns from temporal structure, HERGen~\cite{wang2024hergen} aggregates image sequences by study date, MLRG and PriorRG~\cite{liu2025enhanced,liu2026priorrg} fuse history and clinical context via multi-view longitudinal contrastive pre-training and prior-guided decoding, and HM-RRG~\cite{jiao2026hm} organizes retrieved reports and patient history as hierarchical memory. For fusion, DDaTR~\cite{song2025ddatr} gates multi-scale differences with dynamic residuals, Diff-RRG~\cite{yun2025diffrrg} computes disease-related patch differences and predicts progression labels, BiOTPrompt~\cite{liu2026biotprompt} builds new/resolved prompts with bidirectional optimal transport, MARE~\cite{gao2026mare} reasons by analogy, HC-LLM~\cite{liu2025hc} constrains time-shared and time-specific representations, and TIM~\cite{dong2026tim} iteratively refines the report after generation. These works address \emph{how to represent and access} the history, but fusion strength is learned implicitly at the feature or text level. ARBITER instead compares prior and current evidence per finding in a shared clinical vocabulary before decoding, and factorizes ``whether to revisit'' and ``how much to trust the current evidence'' into two explicit terms.

\paragraph{Anatomical comparison and longitudinal evaluation.} Region-guided generation~\cite{tanida2023interactive} grounds report sentences in local anatomy; BiOTPrompt and MARE handle cross-exam misalignment with optimal transport and adaptive region alignment, and BAAP~\cite{chen2026baap} predicts progression from regional feature differences. ARBITER pools regions softly under anatomical supervision~\cite{seibold2022cxas} and compares regional means and kernel mean embeddings~\cite{gretton2012,rahimi2007rff}, without estimating patch-level transport plans. Standard NLG and clinical-efficacy metrics are computed per exam; LUNGUAGE~\cite{moon2026lunguage} proposes a structured cross-exam benchmark, and ProTrans~\cite{hu2026protrans} and BAAP study directionality in progression classification. Our diagnosis is complementary: it requires no new annotation, measures history dependence directly through counterfactual interventions, and localizes gains and costs to stable and changed findings.

\section{Method}
\label{sec:method}
\begin{figure*}[t]
  \centering
  \includegraphics[width=\linewidth]{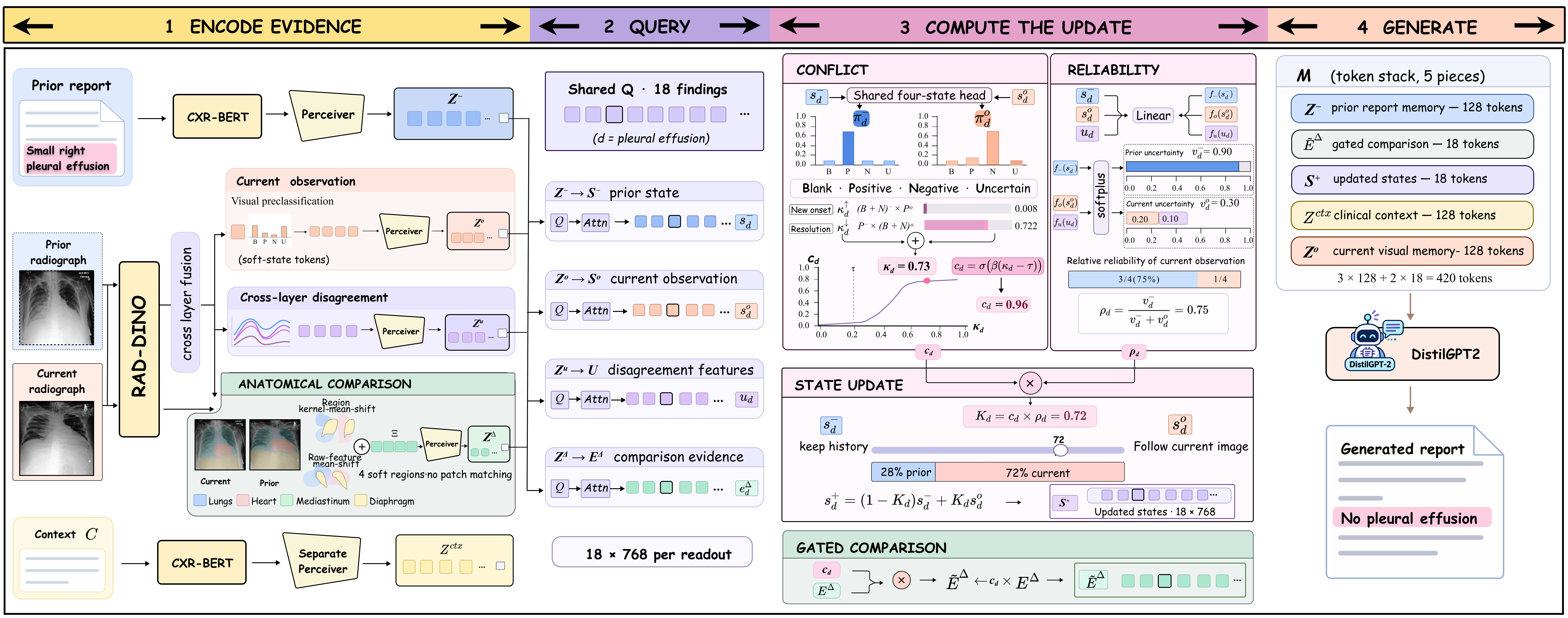}
  \caption{\textbf{Overview of ARBITER.} (1) \emph{Encode evidence}: a frozen RAD-DINO and a trainable CXR-BERT encode both exams' images, the prior report, and clinical context; cross-layer fusion yields the current observation and cross-layer disagreement cues, and a soft anatomical router compares the exams over lungs, heart, mediastinum, and diaphragm. (2) \emph{Query}: shared clinical queries $\mathbf{Q}$ read the prior state $\mathbf{s}_d^-$, current observation $\mathbf{s}_d^o$, disagreement cues, and comparison evidence from the memories. (3) \emph{Compute the update}: the predicted conflict passes a conflict gate $c_d$, the two uncertainties give the relative reliability $\rho_d$, and the gain $K_d=c_d\rho_d$ interpolates between the two states; the same $c_d$ gates the regional evidence. (4) \emph{Generate}: a DistilGPT2~\cite{sanh2019distilbert} decoder cross-attends to the five-part joint memory.}
  \label{fig:overview}
\end{figure*}

ARBITER turns the implicit question ``how much should the history matter'' into an explicit per-finding quantity (\cref{fig:overview}). It reads the prior report and the current image into two sets of states over one clinical vocabulary (\cref{sec:state}), computes a bounded update gain per finding (\cref{sec:gain}), routes a region-level comparison of the two images to the decoder through the same conflict gate (\cref{sec:region}), and decodes the report end to end (\cref{sec:train}).

\subsection{Problem Formulation and Arbitration View}
\label{sec:problem}
Given the current image $I^{\cur}$, clinical context $\mathcal{C}$ (indication and history), and the image $I^{\pri}$ and report $Y^{\pri}$ of the patient's most recent prior exam, the goal is to generate the current report $Y^{\cur}=(w_1,\dots,w_J)$. We fix $D$ clinical findings indexed by $d$. For each finding the model maintains three $h$-dimensional vectors ($h$ is the hidden width): the prior state $\mathbf{s}_d^-$, read from the prior \emph{report}; the current observation $\mathbf{s}_d^o$, from the current image; and the updated state $\mathbf{s}_d^+$, the outcome of arbitration (the prior image is used only for the regional comparison in \cref{sec:region}). The core operation is
\begin{equation}
  \mathbf{s}_d^+=(1-K_d)\,\mathbf{s}_d^-+K_d\,\mathbf{s}_d^o,\qquad K_d\in[0,1].
  \label{eq:update}
\end{equation}
$K_d=0$ keeps the prior statement; $K_d=1$ defers entirely to the current image. History inheriting corresponds to a gain pinned near 0 and history ignoring to a gain pinned near 1; in both, the gain does not vary across findings. ARBITER computes $K_d=c_d\rho_d$ for every finding: the conflict gate $c_d$ answers ``does this prior statement need re-evaluation?'' and the relative reliability $\rho_d$ answers ``how much weight does the current observation deserve?''

\subsection{Comparable Clinical States}
\label{sec:state}
\paragraph{Encoding and cross-layer disagreement.} A frozen RAD-DINO~\cite{perez2025exploring} encodes image $I^a$ ($a\in\{\pri,\cur\}$) into $L$ layers of features $\mathbf{h}_{l,i}$ ($l$ indexes layers; $i=0$ is the global token and $i=1,\dots,N_x$ are patch tokens). A trainable cross-layer fusion attends from the last-layer feature to all layers and adds the result, gated with the mean over layers, as a residual, giving visual tokens $\mathbf{X}^a=[\mathbf{x}_0^a,\dots,\mathbf{x}_{N_x}^a]$. The same module measures how inconsistently the layers represent each token of the current image:
\begin{equation}
  \bm{\delta}_i=\tfrac{1}{L}\textstyle\sum_{l}(\mathbf{h}_{l,i}-\bar{\mathbf{h}}_i)^{\odot2},\quad \bar{\mathbf{h}}_i=\tfrac{1}{L}\textstyle\sum_{l}\mathbf{h}_{l,i},
  \label{eq:div}
\end{equation}
where $(\cdot)^{\odot2}$ is the element-wise square; a projection of $\log(1+\bm{\delta}_i)$ forms the disagreement sequence $\mathbf{U}^{\cur}$, later used to estimate observation reliability. CXR-BERT~\cite{boecking2022making} encodes the prior report and clinical context into $\mathbf{T}^{\pri}$ and $\mathbf{T}^{\ctx}$. In addition, a linear head pre-classifies every finding into four states, $\hat{\bm{\pi}}_d^a$, from the global token $\mathbf{x}_0^a$; state embeddings weighted by $\hat{\bm{\pi}}_d^{\cur}$ form $D$ soft-state tokens $\mathbf{X}^{st}$ appended to the current visual sequence.

\paragraph{Memory compression and shared queries.} A shared Perceiver~\cite{jaegle2021perceiver} $\mathcal{P}$ compresses each sequence into $N_z$ latent tokens: $\mathbf{Z}^-=\mathcal{P}(\mathbf{T}^{\pri})$, $\mathbf{Z}^o=\mathcal{P}([\mathbf{X}^{\cur};\mathbf{X}^{st}])$, $\mathbf{Z}^u=\mathcal{P}(\mathbf{U}^{\cur})$, and $\mathbf{Z}^\Delta=\mathcal{P}(\bm{\Xi})$ ($\bm{\Xi}$ in \cref{sec:region}); a separate Perceiver maps $\mathbf{T}^{\ctx}$ to the context memory $\mathbf{Z}^{\ctx}$. With trainable queries $\mathbf{Q}=[\mathbf{q}_1,\dots,\mathbf{q}_D]$, the read operator is
\begin{equation}
  \Read_\star(\mathbf{q}_d,\mathbf{Z})=\mathrm{LN}_\star\big(\mathbf{q}_d+\mathrm{MHA}_\star(\mathbf{q}_d,\mathbf{Z},\mathbf{Z})\big),
  \label{eq:read}
\end{equation}
where LN is layer normalization, MHA is multi-head attention, and $\star\in\{-,o,u,\Delta\}$ indexes four branches with separate parameters but shared queries. Thus $\mathbf{s}_d^-=\Read_-(\mathbf{q}_d,\mathbf{Z}^-)$ and $\mathbf{s}_d^o=\Read_o(\mathbf{q}_d,\mathbf{Z}^o)$ are two memories' answers to the same question: what is the state of finding $d$?

\paragraph{Four-state head.} A shared linear classifier maps states onto the vocabulary not mentioned (B), positive (P), negative (N), and uncertain (U):
\begin{equation}
  \bm{\pi}_d^\star=\softmax(\mathbf{W}_{cls}\,\mathbf{s}_d^\star),\qquad \star\in\{-,o,+\}.
  \label{eq:cls}
\end{equation}
Shared queries ensure both sides ask about the same finding, and the shared classifier ensures both use the same state definitions, so $\bm{\pi}_d^-$ and $\bm{\pi}_d^o$ are directly comparable. During training, $\bm{\pi}_d^-$ is supervised by prior-report labels and $\bm{\pi}_d^o,\bm{\pi}_d^+$ by current-report labels.

\subsection{Per-Finding Arbitration: Factorized Update Gain}
\label{sec:gain}
\paragraph{Predicted conflict and conflict gate.} Let $p_d^\star=\pi_d^\star(P)$ and $n_d^\star=\pi_d^\star(B)+\pi_d^\star(N)$ for $\star\in\{-,o\}$. B and N both mean the finding is absent, and switches between them mostly reflect writing style, so they are merged only when computing conflict; U counts toward neither side. We define
\begin{equation}
  \kappa_d^\uparrow=n_d^-p_d^o,\quad \kappa_d^\downarrow=p_d^-n_d^o,\quad \kappa_d=\kappa_d^\uparrow+\kappa_d^\downarrow,
  \label{eq:conflict}
\end{equation}
the new-direction, resolved-direction, and total conflict, with $\kappa_d\in[0,1]$. A monotone soft gate maps conflict to re-evaluation strength,
\begin{equation}
  c_d=\sigma\big(\beta(\kappa_d-\tau)\big),
  \label{eq:gate}
\end{equation}
with learnable scalars $\beta>0$ and $\tau\in(0,0.4)$ shared by all findings. At $\kappa_d=0$, $c_d$ attains its floor $\sigma(-\beta\tau)>0$ rather than zero, so the gate alone cannot lock a prior statement; the second factor supplies this.

\paragraph{Relative reliability.} The model predicts a positive uncertainty for each side:
\begin{equation}
  \begin{aligned}
  v_d^-&=\softplus(f_-(\mathbf{s}_d^-))+\epsilon,\\
  v_d^o&=\softplus(f_o(\mathbf{s}_d^o))+\eta\,\softplus(f_u(\mathbf{u}_d))+\epsilon,
  \end{aligned}
  \label{eq:unc}
\end{equation}
where $\mathbf{u}_d=\Read_u(\mathbf{q}_d,\mathbf{Z}^u)$ is the disagreement cue read by the same query, $f_\cdot$ are scalar linear maps, $\eta>0$ is learnable, and $\epsilon$ is a small constant for numerical stability. The second term injects the cross-layer disagreement of \cref{eq:div} into the observation uncertainty. The relative reliability and gain are
\begin{equation}
  \rho_d=\frac{v_d^-}{v_d^-+v_d^o}\in(0,1),\qquad K_d=c_d\,\rho_d ,
  \label{eq:gain}
\end{equation}
where $\rho_d$ has the form of a scalar Kalman gain. Since $c_d,\rho_d\in(0,1)$, $\mathbf{s}_d^+$ is always a convex combination of the two states and the update is bounded; $\mathbf{s}_d^+$ is mapped through \cref{eq:cls} to $\bm{\pi}_d^+$ and so stays within the same vocabulary. We denote all updated states by $\mathbf{S}^+$.

\paragraph{Design rationale.} The product means a prior statement is substantially revised only when there \emph{is} a conflict \emph{and} the current observation is relatively reliable. (i) When prior and current agree, $\kappa_d\approx0$, $c_d$ sits at its floor, and gain supervision (\cref{sec:train}) further drives $K_d$ toward 0 via $\rho_d$, so persistent findings are kept and ignoring is avoided. (ii) When they conflict and the current observation is reliable, $K_d\to1$ and outdated statements are overwritten, avoiding inheriting. (iii) When they conflict but the current observation is unreliable, a small $\rho_d$ suppresses revision, so recognition noise is not mistaken for disease change. Because the gain is per finding, stable cardiomegaly and a resolved effusion in the same exam can be kept and revised, respectively. Compared with regressing the gain with an unconstrained MLP, the factorization restricts the functional form so that each factor has a clear meaning (\cref{sec:ablation}).

\subsection{Gated Anatomical Comparison Evidence}
\label{sec:region}
\Cref{eq:update} arbitrates within the four-state vocabulary, but reports also describe changes beyond it, such as extent and severity, and the prior state is read from text rather than from the prior image. Because patient position and inspiration differ across exams, patch-level correspondence is unreliable, so we compare feature \emph{distributions} within anatomical regions. A shared two-layer router $g_{rt}$ predicts each patch's soft membership in $R$ regions (lungs, heart, mediastinum, diaphragm), $\alpha_{i,r}^a=\sigma([g_{rt}(\mathbf{x}_i^a)]_r)$; it is distilled from offline CXAS~\cite{seibold2022cxas} masks during training and needs no segmentation model at inference. Membership-weighted regional means and kernel mean embeddings~\cite{gretton2012} are
\begin{equation}
  \bar{\mathbf{x}}_r^a=\frac{\sum_i\alpha_{i,r}^a\mathbf{x}_i^a}{\sum_i\alpha_{i,r}^a},\qquad
  \bm{\mu}_r^a=\frac{\sum_i\alpha_{i,r}^a\phi(\mathbf{x}_i^a)}{\sum_i\alpha_{i,r}^a},
  \label{eq:region}
\end{equation}
where $\phi$ is a fixed multi-bandwidth random Fourier feature map~\cite{rahimi2007rff}, so $\|\bm{\mu}_r^{\cur}-\bm{\mu}_r^{\pri}\|^2$ approximates the squared MMD between the two exams' regional feature distributions. To retain the direction of change, region-comparison tokens keep signed differences, with $g_{\ker}$ a learned projection to width $h$:
\begin{equation}
  \bm{\xi}_r=\mathrm{LN}\big(g_{\ker}(\bm{\mu}_r^{\cur}-\bm{\mu}_r^{\pri})+\bar{\mathbf{x}}_r^{\cur}-\bar{\mathbf{x}}_r^{\pri}\big).
  \label{eq:xi}
\end{equation}
After compressing $\bm{\Xi}=[\bm{\xi}_1,\dots,\bm{\xi}_R]$ into $\mathbf{Z}^\Delta$, the same queries read it and the conflict gate scales it per finding:
\begin{equation}
  \mathbf{e}_d^\Delta=\Read_\Delta(\mathbf{q}_d,\mathbf{Z}^\Delta),\qquad \tilde{\mathbf{e}}_d^\Delta=c_d\,\mathbf{e}_d^\Delta .
  \label{eq:evid}
\end{equation}
We gate with $c_d$ rather than $K_d$: comparison evidence supplies image grounding for re-evaluation, so whether it is surfaced should depend only on whether a conflict exists, not on how much of the current observation the state update finally adopts. We call $\tilde{\mathbf{E}}^\Delta=[\tilde{\mathbf{e}}_1^\Delta,\dots,\tilde{\mathbf{e}}_D^\Delta]$ the change-evidence memory: $\mathbf{S}^+$ states the verdict and $\tilde{\mathbf{E}}^\Delta$ supplies the appearance change behind it.

\subsection{Decoding and Training}
\label{sec:train}
The decoder cross-attends to the joint memory $\mathbf{M}=[\mathbf{Z}^-;\tilde{\mathbf{E}}^\Delta;\mathbf{S}^+;\mathbf{Z}^{\ctx};\mathbf{Z}^o]$ ($3N_z+2D$ tokens) and generates the report autoregressively; the raw memories retain details outside the state vocabulary. Arbitration runs only when both a prior image and a non-empty prior report are available; otherwise $K_d=1$ and $\mathbf{Z}^-$ is zeroed, and without a prior image $\mathbf{Z}^\Delta$ is zeroed, so the model falls back to single-exam generation.

\paragraph{Supervision.} Let $y_d^{\cur},y_d^{\pri}\in\{B,P,N,U\}$ be four-state labels from the current and prior reports. $\mathcal{L}_{state}$ applies cross-entropy to $\bm{\pi}_d^-$ (prior labels) and to $\bm{\pi}_d^o,\bm{\pi}_d^+$ (current labels), and $\mathcal{L}_{vis}$ supervises the pre-classifications $\hat{\bm{\pi}}_d^a$ of both exams. \emph{When} to revise is itself supervised by a transition label
\begin{equation}
  z_d=\begin{cases}0,& y_d^{\pri}=y_d^{\cur}\\ +1,& y_d^{\pri}\in\{B,N\},\ y_d^{\cur}=P\\ -1,& y_d^{\pri}=P,\ y_d^{\cur}\in\{B,N\}\end{cases}
  \label{eq:z}
\end{equation}
for stable, new, and resolved findings; other transitions mostly reflect writing style and are excluded. Gain supervision $\mathcal{L}_{gain}=\BCE(K_d,|z_d|)$ pushes the gain toward 0 on stable findings and toward 1 on changed ones. An auxiliary transition head lets $\kappa_d$ decide \emph{whether} a change occurs and $\log(\kappa_d^\uparrow/\kappa_d^\downarrow)$ together with $\mathbf{e}_d^\Delta$ decide its \emph{direction}, giving $\mathcal{L}_{prog}$; $\mathcal{L}_{anat}$ distills the router from CXAS coverage. The overall objective is
\begin{equation}
  \mathcal{L}=\mathcal{L}_{gen}+\lambda_s\mathcal{L}_{state}+\lambda_v\mathcal{L}_{vis}+\lambda_g\mathcal{L}_{gain}+\lambda_p\mathcal{L}_{prog}+\lambda_a\mathcal{L}_{anat},
  \label{eq:loss}
\end{equation}
where $\mathcal{L}_{gen}$ is the label-smoothed negative log-likelihood. Training has two stages: cross-modal contrastive alignment without the decoder, then report generation with \cref{eq:loss}; RAD-DINO stays frozen throughout. We use $h{=}768$, $D{=}18$ (14 CheXpert observations plus 4 additional findings), $N_z{=}128$, and $R{=}4$; notation, loss details, and other hyperparameters are in Appendices~I and~II.

\section{Experiments}
\label{sec:exp}
\subsection{Setup}
\label{sec:setup}
\paragraph{Datasets and metrics.} ARBITER is trained on the MIMIC-CXR~\cite{johnson2019mimic} training split and evaluated on MIMIC-CXR, Longitudinal-MIMIC~\cite{zhu2023longitudinal}, MIMIC-ABN~\cite{ni2020mimicabn}, and IU-Xray~\cite{demner2016iuxray} (zero-shot); splits and external-dataset metrics are detailed in Appendices~III and~IV. NLG metrics are BLEU-1--4 (B-1--4)~\cite{papineni2002bleu}, METEOR (MTR)~\cite{denkowski2011meteor}, ROUGE-L (R-L)~\cite{lin2004rouge}, and CIDEr~\cite{vedantam2015cider}. Clinical efficacy (CE) labels 14 CheXpert~\cite{irvin2019chexpert} observations with CheXbert~\cite{smit2020chexbert} and reports micro P/R/F1 over positive labels. GREEN~\cite{ostmeier2024green} uses an LLM to identify clinically significant errors.

\paragraph{Baselines.} MIMIC-CXR results are taken from the original papers. On Longitudinal-MIMIC, published CE and CIDEr follow different conventions (\eg, macro vs.\ micro averaging), so for the methods marked † in \cref{tab:main} we recompute both from their generated reports. GREEN, external-dataset metrics, and the diagnosis are computed with one evaluator on the generated reports of all methods.

\newcommand{\hc}[1]{\textcolor{arbBrick}{#1}}
\begin{table*}[t]
  \centering
  \caption{\textbf{Comparison with prior methods} on the MIMIC-CXR (top) and Longitudinal-MIMIC (bottom) test sets. Within each dataset, \textbf{bold} is best and \underline{underline} second best. †: CE and CIDEr recomputed from the method's generated reports with the metric definitions used for all rows, since reported conventions differ across papers. ``--'': not reported. The \hc{red} row, History-Copy, returns the prior report as the output.}
  \label{tab:main}
  \footnotesize
  \setlength{\tabcolsep}{5.2pt}
  \begin{tabular}{@{}c@{\hspace{5pt}}llcccccccccc@{}}
    \toprule
    & \multirow{2}{*}{Method} & \multirow{2}{*}{Venue} & \multicolumn{3}{c}{CE} & \multicolumn{7}{c}{NLG} \\
    \cmidrule(lr){4-6}\cmidrule(l){7-13}
    & & & P & R & F1 & B-1 & B-2 & B-3 & B-4 & MTR & R-L & CIDEr \\
    \midrule
    \multirow{11}{*}{\rotatebox[origin=c]{90}{MIMIC-CXR}} & R2Gen~\cite{chen2020generating} & EMNLP'20 & 0.333 & 0.273 & 0.276 & 0.353 & 0.218 & 0.145 & 0.103 & 0.142 & 0.277 & -- \\
    & R2GenCMN~\cite{chen2021cross} & ACL'21 & 0.334 & 0.275 & 0.278 & 0.353 & 0.218 & 0.148 & 0.106 & 0.142 & 0.278 & -- \\
    & KiUT~\cite{huang2023kiut} & CVPR'23 & 0.371 & 0.318 & 0.321 & 0.393 & 0.243 & 0.159 & 0.113 & 0.160 & 0.285 & -- \\
    & R2GenGPT~\cite{wang2023r2gengpt} & Meta-Rad.'23 & 0.392 & 0.387 & 0.389 & 0.411 & 0.267 & 0.186 & 0.134 & 0.160 & 0.297 & -- \\
    & MAN~\cite{shen2024automatic} & AAAI'24 & 0.411 & 0.398 & 0.389 & 0.396 & 0.244 & 0.162 & 0.115 & 0.151 & 0.274 & -- \\
    & EKAGen~\cite{bu2024instance} & CVPR'24 & 0.517 & 0.483 & 0.499 & \sota{0.419} & 0.258 & 0.170 & 0.119 & 0.157 & 0.287 & -- \\
    & DCG~\cite{liang2024divide} & MM'24 & 0.441 & 0.414 & 0.404 & 0.397 & 0.258 & 0.166 & 0.126 & 0.162 & 0.295 & -- \\
    & MPO~\cite{xiao2025radiology} & AAAI'25 & 0.436 & 0.376 & 0.353 & \second{0.416} & 0.269 & 0.191 & 0.139 & 0.162 & 0.309 & -- \\
    & MLRG~\cite{liu2025enhanced} & CVPR'25 & \second{0.549} & 0.468 & 0.505 & 0.411 & 0.277 & 0.204 & 0.158 & 0.176 & 0.320 & 0.360 \\
    & PriorRG~\cite{liu2026priorrg} & AAAI'26 & 0.541 & \second{0.485} & \second{0.511} & 0.412 & \second{0.290} & \second{0.220} & \second{0.175} & \second{0.189} & \second{0.324} & \second{0.407} \\
    & \textbf{ARBITER (Ours)} & -- & \sota{0.556} & \sota{0.508} & \sota{0.531} & \sota{0.419} & \sota{0.297} & \sota{0.227} & \sota{0.181} & \sota{0.195} & \sota{0.332} & \sota{0.440} \\
    \midrule
    \multirow{9}{*}{\rotatebox[origin=c]{90}{Longitudinal-MIMIC}} & \hc{History-Copy} & \hc{--} & \hc{0.517} & \hc{0.513} & \hc{\second{0.515}} & \hc{0.394} & \hc{0.238} & \hc{0.156} & \hc{0.108} & \hc{0.160} & \hc{0.266} & \hc{0.158} \\
    & HERGen†~\cite{wang2024hergen} & ECCV'24 & 0.497 & 0.397 & 0.442 & 0.389 & 0.242 & 0.163 & 0.117 & 0.155 & 0.282 & 0.086 \\
    & HC-LLM†~\cite{liu2025hc} & AAAI'25 & 0.497 & 0.384 & 0.433 & 0.399 & 0.245 & 0.164 & 0.116 & 0.160 & 0.269 & 0.112 \\
    & DDaTR†~\cite{song2025ddatr} & TMI'25 & 0.506 & \second{0.517} & 0.511 & 0.369 & 0.223 & 0.143 & 0.105 & 0.156 & 0.266 & 0.076 \\
    & Diff-RRG~\cite{yun2025diffrrg} & MICCAI'25 & 0.528 & 0.430 & 0.474 & 0.405 & 0.251 & 0.169 & 0.120 & 0.164 & 0.276 & 0.218 \\
    & MARE†~\cite{gao2026mare} & AAAI'26 & 0.508 & 0.404 & 0.450 & 0.409 & \second{0.265} & \second{0.184} & \second{0.133} & 0.161 & \second{0.291} & \second{0.271} \\
    & BiOTPrompt†~\cite{liu2026biotprompt} & CVPR'26 & \second{0.531} & 0.351 & 0.423 & 0.397 & 0.253 & 0.174 & 0.126 & 0.155 & 0.285 & 0.236 \\
    & TIM†~\cite{dong2026tim} & CVPR'26 & 0.524 & 0.427 & 0.471 & \sota{0.430} & \second{0.265} & 0.179 & 0.124 & \second{0.185} & 0.287 & 0.088 \\
    & \textbf{ARBITER (Ours)} & -- & \sota{0.587} & \sota{0.538} & \sota{0.561} & \second{0.418} & \sota{0.296} & \sota{0.225} & \sota{0.180} & \sota{0.196} & \sota{0.332} & \sota{0.445} \\
    \bottomrule
  \end{tabular}
\end{table*}

\begin{table*}[t]
  \centering
  \caption{\textbf{History-dependence diagnosis (\%)} on Longitudinal-MIMIC. New/Res./Stable/Changed: accuracy on the corresponding units under \emph{full}. Net gain: change of \emph{full} relative to \emph{none} (95\% CI in brackets). SCR: lower is better. HFR and swap drop (accuracy over all units under \emph{full} minus that under \emph{swap}) measure sensitivity to wrong history. micro-F1 is computed over 13 binarized (positive/non-positive) findings. History-Copy outputs the prior report's labels.}
  \label{tab:diag}
  \footnotesize
  \setlength{\tabcolsep}{3.2pt}
  \begin{tabular}{@{}llcccccccccc@{}}
    \toprule
    \multirow{2}{*}{Model} & \multirow{2}{*}{Type} & \multicolumn{4}{c}{Accuracy (\emph{full})} & \multicolumn{2}{c}{Net gain} & \multirow{2}{*}{SCR$\downarrow$} & \multirow{2}{*}{HFR$\downarrow$} & Swap & \multirow{2}{*}{micro-F1} \\
    \cmidrule(lr){3-6}\cmidrule(lr){7-8}
    & & New & Res. & Stable & Changed & Stable & Changed & & & drop$\downarrow$ & \\
    \midrule
    History-Copy & copy & -- & -- & -- & -- & -- & -- & -- & -- & 7.9 & 52.2 \\
    HERGen & ignore & 28.2 & 78.8 & 89.5 & 53.5 & $+$0.2 {\scriptsize[$-$0.1, 0.6]} & $-$0.3 {\scriptsize[$-$1.5, 0.9]} & 46.5 & 13.8 & 0.6 & 46.3 \\
    BiOTPrompt & ignore & 25.2 & 80.6 & 89.7 & 52.9 & $-$0.2 {\scriptsize[$-$0.5, 0.1]} & $-$1.1 {\scriptsize[$-$2.2, 0.1]} & 47.1 & 17.0 & 0.7 & 43.4 \\
    HC-LLM & inherit & 8.9 & 50.3 & 93.7 & 29.6 & $+$6.8 {\scriptsize[6.0, 7.6]} & $-$21.0 {\scriptsize[$-$22.7, $-$19.4]} & 70.4 & 61.9 & 4.2 & 44.0 \\
    DDaTR & inherit & 33.7 & 64.9 & 92.8 & 49.3 & $+$2.5 {\scriptsize[2.1, 2.9]} & $-$7.8 {\scriptsize[$-$8.9, $-$6.5]} & 50.7 & 28.1 & 2.0 & 52.7 \\
    Diff-RRG & inherit & 15.9 & 52.1 & 93.6 & 34.0 & $+$6.2 {\scriptsize[5.6, 6.9]} & $-$18.7 {\scriptsize[$-$20.6, $-$16.9]} & 66.0 & 53.9 & 3.8 & 48.7 \\
    MARE & inherit & 16.0 & 61.0 & 92.8 & 38.5 & $+$4.8 {\scriptsize[4.2, 5.4]} & $-$13.8 {\scriptsize[$-$15.4, $-$12.2]} & 61.5 & 48.3 & 3.6 & 46.7 \\
    TIM & inherit & 17.0 & 56.3 & 93.4 & 36.7 & $+$4.8 {\scriptsize[4.2, 5.5]} & $-$16.2 {\scriptsize[$-$17.8, $-$14.5]} & 63.3 & 48.8 & 3.2 & 48.4 \\
    \textbf{ARBITER (Ours)} & arbitrate & \sota{38.0} & 75.4 & 92.0 & \sota{56.7} & $+$1.0 {\scriptsize[0.6, 1.4]} & $-$2.8 {\scriptsize[$-$4.2, $-$1.4]} & \sota{43.3} & 19.7 & 1.0 & \sota{56.6} \\
    \bottomrule
  \end{tabular}
\end{table*}

\subsection{Main Results}
\label{sec:main}
\paragraph{MIMIC-CXR.} ARBITER attains the highest CE P/R/F1 (0.556/0.508/0.531; \cref{tab:main}, top), improving F1 and recall over the runner-up PriorRG by 2.0 and 2.3 points. It is also best on BLEU-2--4, METEOR, ROUGE-L, and CIDEr and ties EKAGen for the best BLEU-1. MLRG and PriorRG likewise exploit longitudinal history and clinical context, so these gains are not explained by access to such inputs alone.

\paragraph{Longitudinal-MIMIC.} All baselines in the bottom half are designed for longitudinal generation. ARBITER reaches CE P/R/F1 of 0.587/0.538/0.561, with F1 4.6 points above History-Copy and 5.0 points above the strongest longitudinal baseline, DDaTR, and is best on BLEU-2--4, METEOR, ROUGE-L, and CIDEr: BLEU-4 exceeds the runner-up by 4.7 points and CIDEr rises from 0.271 to 0.445. Its BLEU-1 is slightly below TIM's (0.418 vs.\ 0.430).

\begin{figure}[t]
  \centering
  \includegraphics[width=\linewidth]{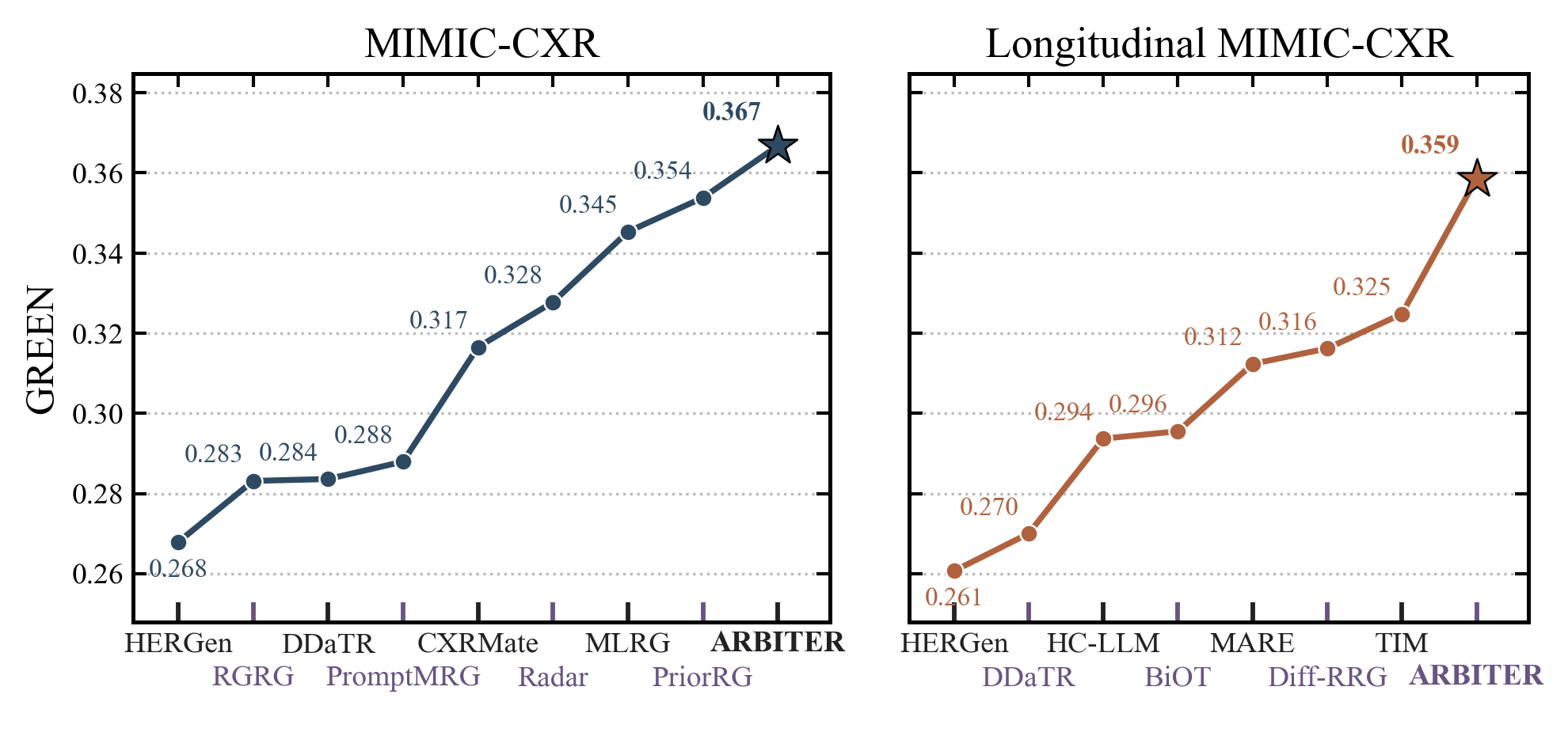}
  \caption{\textbf{GREEN comparison.} Each dot is a method's mean GREEN on the test set, sorted in ascending order; the star marks ARBITER. Left: MIMIC-CXR; right: Longitudinal-MIMIC.}
  \label{fig:green}
\end{figure}

\begin{table}[t]
  \centering
  \caption{\textbf{Zero-shot results on IU-Xray.} ARBITER uses its MIMIC-CXR weights without fine-tuning; baselines use released or reproduced longitudinal weights. Every model sees only the first image of the current exam and no history. CE-ma/CE-mi: CheXbert macro/micro F1 over 14 labels (not comparable to the positive-label CE of \cref{tab:main}); BERTSc.: BERTScore~\cite{zhang2020bertscore}; 1/RQ: 1/RadCliQ-v1~\cite{yu2023radcliq}.}
  \label{tab:iu}
  \footnotesize
  \setlength{\tabcolsep}{3pt}
  \begin{tabular}{@{}lccccc@{}}
    \toprule
    Method & B-1 & CE-ma F1 & CE-mi F1 & BERTSc. & 1/RQ \\
    \midrule
    HERGen & \second{0.322} & \second{0.141} & \second{0.518} & \second{0.425} & \sota{1.066} \\
    HC-LLM & 0.273 & 0.078 & 0.344 & 0.365 & 0.962 \\
    Diff-RRG & 0.265 & 0.099 & 0.466 & 0.371 & 0.982 \\
    MARE & 0.244 & 0.118 & 0.510 & 0.359 & 0.953 \\
    BiOTPrompt & 0.269 & 0.071 & 0.106 & 0.375 & 0.947 \\
    TIM & 0.253 & 0.073 & 0.427 & 0.364 & 0.995 \\
    ARBITER & \sota{0.326} & \sota{0.254} & \sota{0.580} & \sota{0.437} & \second{1.038} \\
    \bottomrule
  \end{tabular}
\end{table}

\paragraph{GREEN.} Word-overlap and label-level metrics do not separate clinically important errors from minor ones, so we further evaluate with GREEN (\cref{fig:green}). ARBITER scores 0.367 on MIMIC-CXR, above PriorRG (0.354) and MLRG (0.345), and 0.359 on Longitudinal-MIMIC, 0.034 above the runner-up TIM (0.325) and 0.043--0.098 above the other longitudinal methods.

\paragraph{External datasets.} \Cref{tab:iu} reports zero-shot results on IU-Xray. ARBITER is best on BLEU-1 and BERTScore and leads clearly on CE, with macro F1 0.254 and micro F1 0.580 against 0.141 and 0.518 for the runner-up HERGen; on 1/RadCliQ-v1 it is second to HERGen (1.038 vs.\ 1.066). Appendix~IV gives the remaining IU-Xray metrics and all 15 metrics on MIMIC-ABN, where ARBITER is best on every one. Extended entity- and semantic-level metrics on Longitudinal-MIMIC are in Appendix~IX, where ARBITER is best on all but CE5 micro F1.

\begin{figure*}[t]
  \centering
  \includegraphics[width=\linewidth]{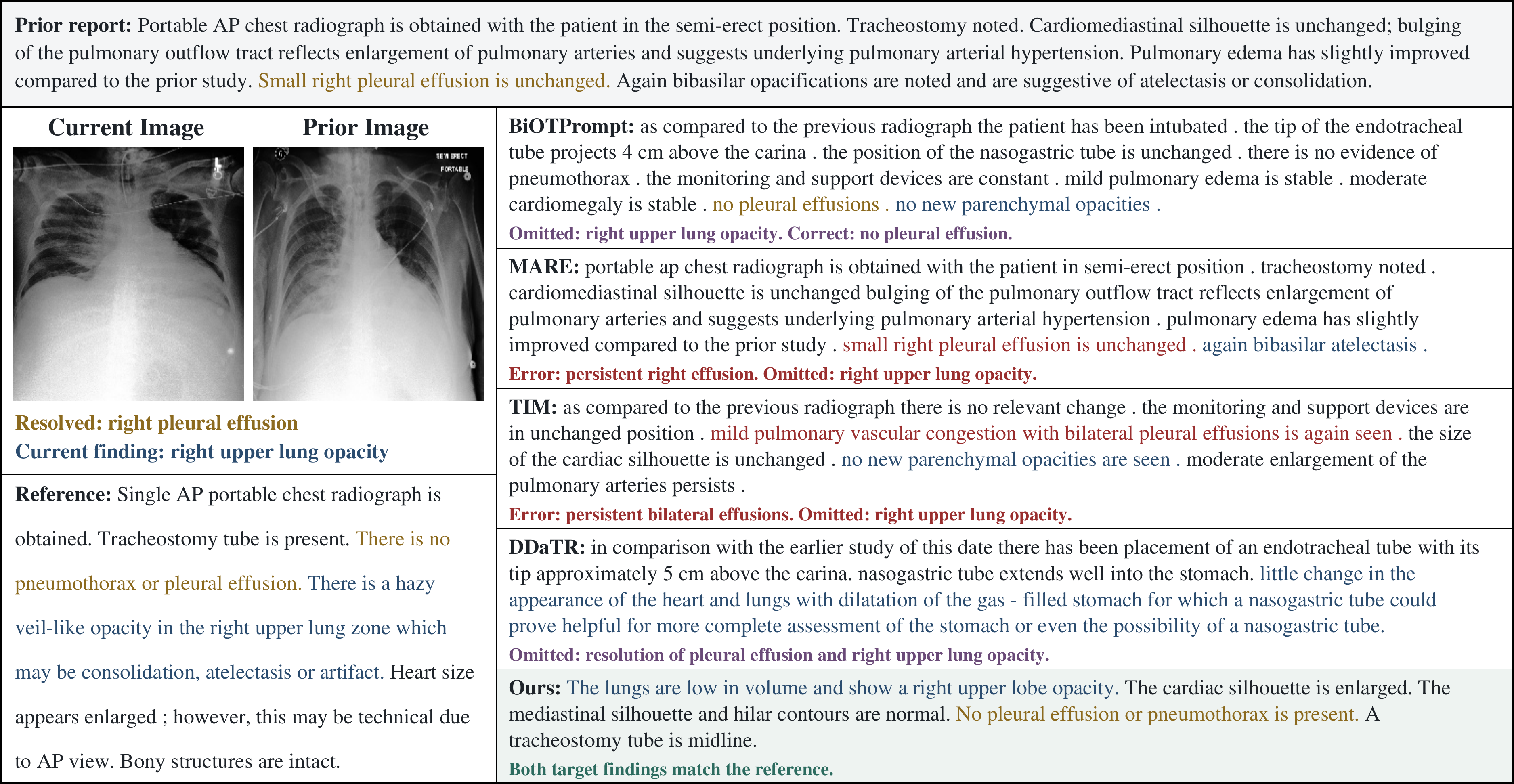}
  \caption{\textbf{Qualitative comparison.} The prior report is shown at the top. The right pleural effusion seen on the prior exam has resolved in the current exam (ochre), and the current exam shows a right upper-zone opacity not described in the prior report (navy). Red marks prior findings that are wrongly carried forward; purple and red annotations list the target findings each method misses or gets wrong.}
  \label{fig:qual}
\end{figure*}

\begin{figure}[t]
  \centering
  \includegraphics[width=\linewidth]{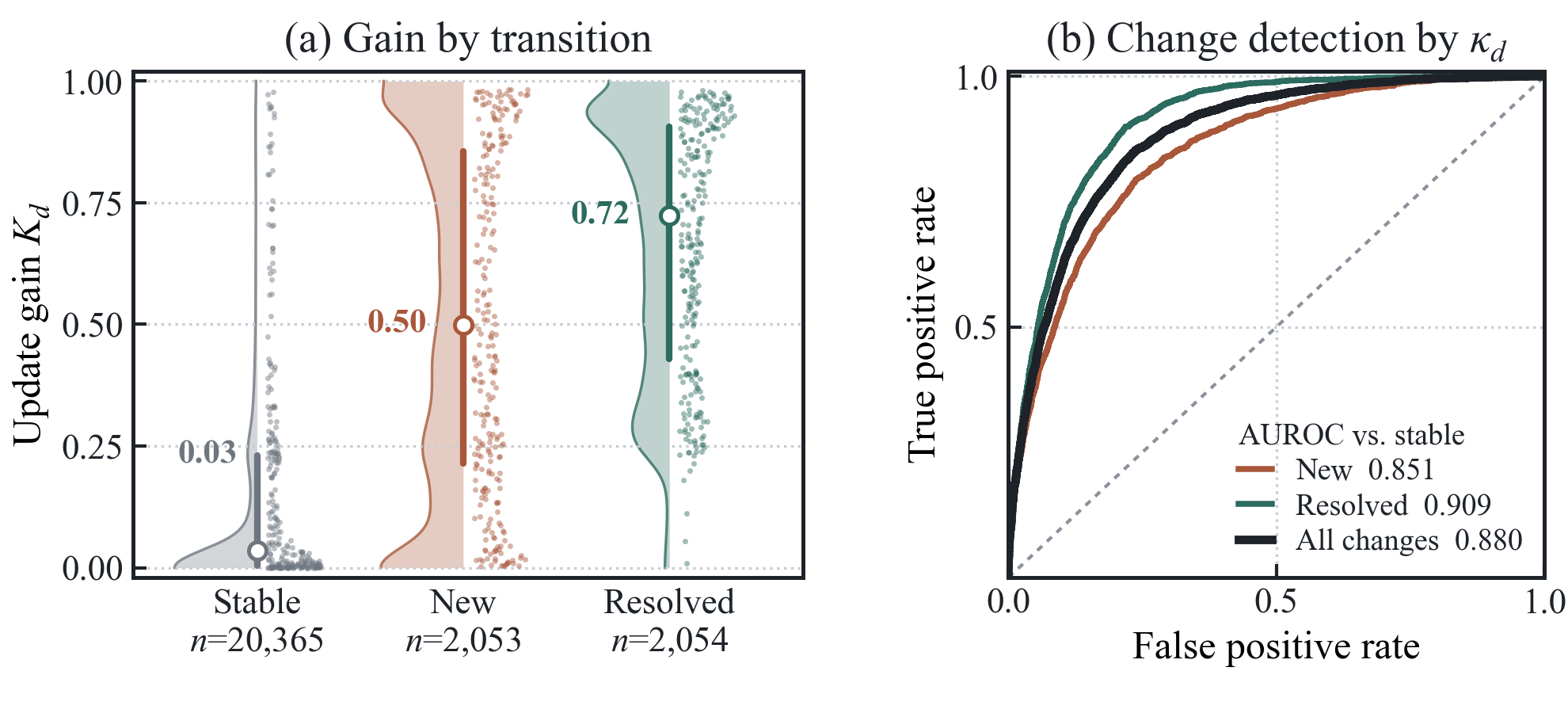}
  \caption{\textbf{Analysis of the update gain} (Longitudinal-MIMIC, 24,472 units, \emph{full}). (a) Distribution of $K_d$ on stable, new, and resolved units: kernel density (left) and randomly sampled units (right); bars show interquartile ranges, and white dots with numbers show medians. (b) ROC curves for separating changed from stable units with the total conflict $\kappa_d$.}
  \label{fig:mechanism}
\end{figure}

\subsection{History-Dependence Diagnosis}
\label{sec:diag}
\paragraph{Protocol.} \emph{full} feeds each model its native history input; \emph{none} uses each model's native no-history path (models without one receive the current image in place of the prior image and an empty prior report; Appendix~V); \emph{swap} replaces the entire prior exam with another patient's (patient-level derangement). The reference, prior, and generated reports are all labeled by the same CheXbert over 13 findings (excluding No Finding); following prior studies on MIMIC-CXR~\cite{hu2024enhancing,tayebiarasteh2026resolution,haque2023effect}, we treat explicitly negative and unmentioned findings as non-positive and binarize labels into positive/non-positive; a unit is an exam$\times$finding pair, and units whose reference or prior label is uncertain are dropped, leaving 24,472 units grouped into stable-positive, stable-non-positive, new, and resolved. The net gain is the accuracy change of \emph{full} over \emph{none}. The stale-copy rate (SCR) is the fraction of changed units whose prediction equals the prior label (with binary labels, $100-$ the changed accuracy), and the history-following rate (HFR) is the fraction of \emph{swap} predictions that flip from the original prior label to the donor's; the swap drop is the accuracy over all units under \emph{full} minus that under \emph{swap}, in points. CIs use a patient-level bootstrap (2,000 resamples).

\paragraph{Two failure modes.} For HERGen and BiOTPrompt, net gains on stable and changed units are indistinguishable from zero and HFR is only 13.8--17.0\%: they make almost no use of the history, at the cost of the lowest stable-finding accuracy of all models (89.5--89.7\%), with only 47.9\% and 44.5\% on persistent positives. Their resolved-finding accuracy is high (78.8--80.6\%), but this is not evidence of verified resolution: unaware that the finding was present before, they are credited whenever they do not report it, and they fail to report more than half of the positives that persist. HC-LLM, DDaTR, Diff-RRG, MARE, and TIM show the opposite pattern: history improves stable findings by 2.5--6.8 points but costs 7.8--21.0 points on changed ones; their resolved-finding accuracy is only 50.3--64.9\%, far below that of ignoring models, and HFR reaches 28.1--61.9\%. HC-LLM is the extreme case: real history lowers its changed accuracy by 21.0 points, and its accuracy on new findings is only 8.9\%. Six of the seven baselines have a lower micro-F1 than simply copying the prior (52.2\%).

\paragraph{ARBITER.} ARBITER has the highest accuracy on changed (56.7\%) and new (38.0\%) findings, and its accuracy on persistent positives (64.5\%) exceeds that of history-ignoring models by 16.6--20.0 points. It obtains a significant positive gain on stable findings ($+$1.0, CI [0.6, 1.4]) and only a 1.0-point drop under \emph{swap}, versus 2.0--4.2 for inheriting models. Its changed-finding net loss is only $-$2.8, versus $-$7.8 to $-$21.0 for inheriting models. Its outputs reach a ROUGE-L of 0.230 against the prior report, on par with the 0.233 between the true current and prior reports, so it copies the prior no more than real reports do.

\paragraph{Gain mechanism.} We record $K_d$ and $\kappa_d$ under \emph{full} on the same units (\cref{fig:mechanism}). The median gain is only 0.03 on stable units versus 0.50 and 0.72 on new and resolved units; the mean gain differences of new and resolved relative to stable are $+$0.362 [0.345, 0.379] and $+$0.508 [0.491, 0.525]. Using $\kappa_d$ to separate changed from stable units gives an AUROC of 0.880 [0.873, 0.887] (0.851 for new, 0.909 for resolved), and every one of the 13 findings exceeds 0.70 individually. The gain thus opens mainly on findings that need revision and stays near zero on stable ones; per-finding AUROCs and gating cases are in Appendices~VI and~VII.

\subsection{Ablation Study}
\label{sec:ablation}
\begin{table}[t]
  \centering
  \caption{\textbf{Ablations on Longitudinal-MIMIC.} CE: micro-F1 over 14 positive labels. New, Res., and Changed: CheXbert accuracy (\%) on new, resolved, and all changed findings, defined as in \cref{tab:diag}. \textbf{Bold}: best; \underline{underline}: second best.}
  \label{tab:ablation}
  \footnotesize
  \setlength{\tabcolsep}{3.6pt}
  \begin{tabular}{@{}lccccc@{}}
    \toprule
    Setting & B-1 & CE F1 & New & Res. & Changed \\
    \midrule
    w/o change-evidence memory & 0.385 & 0.542 & 33.56 & 70.90 & 52.23 \\
    w/o updated-state memory & 0.379 & \second{0.546} & 34.92 & 68.87 & 51.90 \\
    fixed $K{=}0$ & 0.383 & 0.536 & 31.46 & 67.04 & 49.25 \\
    fixed $K{=}1$ & 0.379 & 0.531 & 34.32 & 71.29 & 52.81 \\
    conflict only, $K{=}c$ & 0.393 & 0.535 & 33.51 & 71.48 & 52.50 \\
    reliability only, $K{=}\rho$ & 0.381 & 0.541 & 35.12 & 71.04 & 53.08 \\
    MLP gain & 0.399 & 0.538 & 33.22 & 70.77 & 52.00 \\
    ungated change evidence & \second{0.408} & 0.545 & \second{35.56} & \second{72.09} & \second{53.83} \\
    \midrule
    \textbf{ARBITER (full)} & \sota{0.418} & \sota{0.561} & \sota{38.00} & \sota{75.40} & \sota{56.72} \\
    \bottomrule
  \end{tabular}
\end{table}

\textbf{Gain form} (\cref{tab:ablation}). Fixing $K{=}0$, which always keeps the prior state, gives the lowest new, resolved, and changed accuracy of all variants (31.46/67.04/49.25\%), mirroring the inheriting behavior of \cref{sec:diag}. Fixing $K{=}1$ recovers part of the changed accuracy (52.81\%) but has the lowest CE micro-F1 (0.531), the cost of discarding the prior state. Using the conflict gate or the reliability alone stays within 0.3 points of $K{=}1$ (52.50\% and 53.08\%), so neither factor suffices on its own; only their product reaches 56.72\%. An unconstrained MLP gain is 4.7 points lower on changed findings, indicating that the benefit comes from the factorized form rather than from learning a gain as such. \textbf{Decoder memories.} Removing the updated-state memory hurts resolved findings most ($-$6.5 points), in line with its role of overwriting outdated statements, whereas removing the change-evidence memory costs about 4.5 points on both new and resolved findings. \textbf{Evidence gating.} Passing the comparison evidence ungated is the strongest variant on changed findings, yet it remains 2.9 points below the full model there and 1.6 points below on CE micro-F1: the evidence helps most when it is surfaced only where a conflict is predicted.

\subsection{Qualitative Analysis}
\label{sec:qual}
\Cref{fig:qual} shows a resolving pleural effusion: the reference states that the effusion is no longer present and notes a new right upper-zone opacity. MARE restates the prior almost verbatim (``small right pleural effusion is unchanged'') and TIM reports recurrent bilateral effusions, both typical inheriting errors, and both miss the new opacity; BiOTPrompt correctly reports no effusion but also misses the opacity; DDaTR reports ``little change in the appearance of the heart and lungs'' and captures neither target finding. In the same report, ARBITER revises the resolved effusion while keeping the persistent tracheostomy tube, and it also describes the new right upper-zone opacity. Because the prior already records bibasilar opacities, this finding remains ``lung opacity: positive'' in the four-state vocabulary; what changes is its location rather than its state, the kind of out-of-vocabulary change that the region-comparison evidence of \cref{sec:region} is designed to supply. Two additional cases, with a new and a persistent finding, are in Appendix~VIII.

\section{Discussion and Conclusion}
\label{sec:conclusion}
Our diagnosis exposes a trade-off in history use: inheriting models gain on stable findings but pay more on changed ones, and their HFR of 28.1--61.9\% shows that this ``retention'' largely restates the history rather than reflecting the current image; ignoring models show neither effect. ARBITER reaches a better balance by arbitrating per finding, with the product of conflict and relative reliability setting how far each finding is revised. \textbf{Limitations.} ARBITER's absolute accuracy on changed findings remains limited (38.0\% on new findings), and adding history still costs 2.8 points on them. A likely cause is that change is rare (16.8\% of diagnosis units), so gain and state supervision are dominated by stable samples; explicit progression supervision is a natural next step.

\FloatBarrier
\section*{LLM Usage Statement}
OpenAI Codex and Anthropic Claude were used to help organize arguments, draft and revise text, collate experimental results, and check citations. The authors verified the final text and all scientific claims.

{
    \small
    \bibliographystyle{ieeenat_fullname}
    \bibliography{main}
}

\clearpage
\setcounter{section}{0}
\setcounter{table}{0}
\setcounter{figure}{0}
\setcounter{equation}{0}
\renewcommand{\thesection}{\Roman{section}}
\renewcommand{\thetable}{S\arabic{table}}
\renewcommand{\thefigure}{S\arabic{figure}}
\renewcommand{\theequation}{S\arabic{equation}}
\renewcommand{\theHsection}{appendix.\Roman{section}}
\renewcommand{\theHtable}{appendix.S\arabic{table}}
\renewcommand{\theHfigure}{appendix.S\arabic{figure}}
\renewcommand{\theHequation}{appendix.S\arabic{equation}}
\maketitlesupplementary
\addtocontents{toc}{\protect\setcounter{tocdepth}{1}}
\renewcommand{\dblfloatpagefraction}{0.75}%
\renewcommand{\thesection}{\Roman{section}}

{\small\setcounter{tocdepth}{1}%
 \makeatletter\renewcommand*\l@section{\@dottedtocline{1}{0em}{2.6em}}%
 \def\numberline#1\hskip -1em.~{\hb@xt@\@tempdima{#1.\hfil}}\makeatother
 \tableofcontents}

\section{Notation}
\label{app:notation}
\Cref{tab:notation} lists all symbols, grouped by the section where they first appear. Superscripts $\cur/\pri$ indicate data from the current/prior exam; superscripts $-$, $o$, $+$ denote the prior state, current observation, and updated state; superscripts $u$, $\Delta$, $\ctx$ are used only for memories and read branches.

\begin{table*}[t]
  \centering
  \caption{\textbf{Notation.} ``Where'' refers to a section or equation of the main paper; numbers prefixed with S refer to this appendix.}
  \label{tab:notation}
  \footnotesize
  \begin{tabular}{@{}p{0.27\linewidth}p{0.55\linewidth}l@{}}
    \toprule
    Symbol & Meaning & Where \\
    \midrule
    \multicolumn{3}{@{}l}{\textit{Indices and sizes}} \\
    $d,\ D$ & index and number of clinical findings ($D=18$) & \cref*{sec:problem} \\
    $a$ & exam index, $\pri$ or $\cur$ & \cref*{sec:state} \\
    $i,\ N_x$ & index and number of patch tokens; $i=0$ is the global token & \cref*{sec:state} \\
    $l,\ L$ & layer index and number of layers of the visual encoder & \cref*{sec:state} \\
    $r,\ R$ & index and number of anatomical regions ($R=4$) & \cref*{sec:region} \\
    $j,\ J$ & report token index and report length & \cref*{sec:problem} \\
    $h,\ N_z$ & hidden width, latent tokens per memory & \cref*{sec:problem,sec:state} \\
    $F$ & random-Fourier-feature dimension & \cref{eq:rff} \\
    \multicolumn{3}{@{}l}{\textit{Inputs and encoding}} \\
    $I^{\cur},\ I^{\pri}$ & current image, prior image & \cref*{sec:problem} \\
    $Y^{\pri},\ Y^{\cur},\ w_j$ & prior report, current (target) report, and its $j$-th token & \cref*{sec:problem} \\
    $\mathcal{C}$ & clinical context of the current exam (indication and history) & \cref*{sec:problem} \\
    $\mathbf{h}_{l,i},\ \bar{\mathbf{h}}_i$ & layer-$l$ feature of token $i$ and its layer mean & \cref*{eq:div} \\
    $\bm{\delta}_i,\ \mathbf{U}^{\cur}$ & cross-layer disagreement and the derived disagreement tokens & \cref*{eq:div} \\
    $\mathbf{X}^a,\ \mathbf{x}_i^a$ & visual token sequence of exam $a$ and its $i$-th token & \cref*{sec:state} \\
    $\mathbf{T}^{\pri},\ \mathbf{T}^{\ctx}$ & text token features of the prior report and clinical context & \cref*{sec:state} \\
    $\hat{\bm{\pi}}_d^a,\ \mathbf{W}_d^{vis}$ & four-state pre-classification from the global token and its weights & \cref{eq:soft} \\
    $\mathbf{X}^{st}$ & $D$ soft-state tokens & \cref*{sec:state} \\
    \multicolumn{3}{@{}l}{\textit{Memories and states}} \\
    $\mathcal{P},\ \mathcal{P}_{\ctx}$ & shared Perceiver, context-specific Perceiver & \cref{eq:mem} \\
    $\mathbf{Z}^-,\mathbf{Z}^o,\mathbf{Z}^u,\mathbf{Z}^\Delta,\mathbf{Z}^{\ctx}$ & prior-report, current-visual, disagreement, region-comparison, and context memories & \cref{eq:mem} \\
    $\mathbf{Q},\ \mathbf{q}_d$ & shared clinical queries and the query of finding $d$ & \cref*{sec:state} \\
    $\Read_\star$ & read operator, $\star\in\{-,o,u,\Delta\}$ & \cref*{eq:read} \\
    $\mathbf{s}_d^-,\ \mathbf{s}_d^o,\ \mathbf{s}_d^+$ & prior state, current observation, updated state & \cref*{eq:update} \\
    $\mathbf{W}_{cls},\ \bm{\pi}_d^\star$ & shared four-state classifier and state distribution, $\star\in\{-,o,+\}$ & \cref*{eq:cls} \\
    $B,P,N,U$ & not mentioned, positive, negative, uncertain & \cref*{sec:state} \\
    \multicolumn{3}{@{}l}{\textit{Arbitration}} \\
    $p_d^\star,\ n_d^\star$ & positive and absent (B$+$N) probabilities, $\star\in\{-,o\}$ & \cref*{sec:gain} \\
    $\kappa_d^\uparrow,\ \kappa_d^\downarrow,\ \kappa_d$ & new-direction, resolved-direction, and total conflict & \cref*{eq:conflict} \\
    $c_d,\ \beta,\ \tau$ & conflict gate, its slope and threshold & \cref*{eq:gate} \\
    $\mathbf{u}_d$ & disagreement cue read by $\mathbf{q}_d$ & \cref*{eq:unc} \\
    $v_d^-,\ v_d^o$ & uncertainties of the prior state and current observation & \cref*{eq:unc} \\
    $f_-,f_o,f_u,\ \eta,\ \epsilon$ & scalar linear maps, disagreement coefficient, stability constant & \cref*{eq:unc} \\
    $\rho_d,\ K_d$ & relative reliability of the current observation, update gain & \cref*{eq:gain} \\
    $\mathbf{S}^+$ & all updated states (updated-state memory) & \cref*{sec:gain} \\
    \multicolumn{3}{@{}l}{\textit{Regional comparison}} \\
    $g_{rt},\ \alpha_{i,r}^a$ & anatomical router and soft membership of patch $i$ in region $r$ & \cref*{sec:region} \\
    $\bar{\mathbf{x}}_r^a,\ \bm{\mu}_r^a$ & regional mean and regional kernel mean embedding & \cref*{eq:region} \\
    $\phi,\ \bm{\Omega},\ \bm{\psi},\ b$ & random Fourier feature map, frequencies, phases, bandwidths & \cref{eq:rff} \\
    $g_{\ker},\ \bm{\xi}_r,\ \bm{\Xi}$ & projection of the kernel-embedding difference, region tokens and their sequence & \cref*{eq:xi} \\
    $\mathbf{e}_d^\Delta,\ \tilde{\mathbf{e}}_d^\Delta,\ \tilde{\mathbf{E}}^\Delta$ & comparison evidence of finding $d$, gated evidence, change-evidence memory & \cref*{eq:evid} \\
    \multicolumn{3}{@{}l}{\textit{Decoding and training}} \\
    $\mathbf{M}$ & joint decoder memory & \cref*{sec:train} \\
    $\theta$ & all trainable parameters & \cref{eq:losses} \\
    $y_d^{\cur},\ y_d^{\pri}$ & four-state labels from the current and prior reports & \cref*{sec:train} \\
    $z_d$ & transition label: $0$ stable, $+1$ new, $-1$ resolved & \cref*{eq:z} \\
    $\bm{\nu}_d,\ \zeta_d,\ \gamma,\ f_{dir}$ & transition-head distribution, new-direction probability, decay rate, direction map & \cref{eq:prog} \\
    $t_{i,r}^a$ & CXAS region coverage (router distillation target) & \cref{app:impl} \\
    $\mathcal{L}_{gen},\mathcal{L}_{state},\mathcal{L}_{vis}$ & generation, state, and visual pre-classification losses & \cref{eq:losses} \\
    $\mathcal{L}_{gain}$ & gain loss & \cref*{sec:train} \\
    $\mathcal{L}_{prog},\mathcal{L}_{anat},\mathcal{L}_{align}$ & transition, anatomical distillation, and cross-modal alignment losses & \cref{app:impl} \\
    $\lambda_s,\lambda_v,\lambda_g,\lambda_p,\lambda_a$ & auxiliary loss weights & \cref*{eq:loss} \\
    \bottomrule
  \end{tabular}
\end{table*}

\section{Method and Implementation Details}
\label{app:impl}
\paragraph{Soft-state conditioning.} Before compression, a linear classifier pre-classifies every finding into four states from the global token:
\begin{equation}
  \hat{\bm{\pi}}_d^a=\softmax(\mathbf{W}_d^{vis}\mathbf{x}_0^a),\qquad \mathbf{W}_d^{vis}\in\mathbb{R}^{4\times h}.
  \label{eq:soft}
\end{equation}
For the current image, four learnable state embeddings are weighted by $\hat{\bm{\pi}}_d^{\cur}$ and added to an identity embedding of finding $d$, giving soft-state tokens $\mathbf{X}^{st}\in\mathbb{R}^{D\times h}$ that are appended to $\mathbf{X}^{\cur}$ to inject explicit clinical conditioning into the visual stream; $\hat{\bm{\pi}}_d^{\pri}$ of the prior image serves only as auxiliary supervision. In the cross-layer fusion, $\mathbf{h}_{l,i}$ already includes a layer embedding and local mixing along depth, and the fused output is projected and augmented with view-position and exam-order embeddings.

\paragraph{Memory compression.} The shared Perceiver $\mathcal{P}$ compresses sequences of any length into $N_z$ latent tokens of width $h$:
\begin{equation}
  \begin{aligned}
  \mathbf{Z}^-&=\mathcal{P}(\mathbf{T}^{\pri}), & \mathbf{Z}^o&=\mathcal{P}([\mathbf{X}^{\cur};\mathbf{X}^{st}]),\\
  \mathbf{Z}^u&=\mathcal{P}(\mathbf{U}^{\cur}), & \mathbf{Z}^\Delta&=\mathcal{P}(\bm{\Xi}).
  \end{aligned}
  \label{eq:mem}
\end{equation}
Sharing the compressor places text and image memories in one latent space; the clinical context is compressed by an architecturally identical Perceiver $\mathcal{P}_{\ctx}$ with separate parameters into $\mathbf{Z}^{\ctx}$.

\paragraph{Random Fourier features.} In \cref*{eq:region},
\begin{equation}
  \phi(\mathbf{x})=\sqrt{2/F}\,\cos\big(\bm{\Omega}^\top\mathrm{LN}(\mathbf{x})+\bm{\psi}\big),
  \label{eq:rff}
\end{equation}
where $\bm{\Omega}\in\mathbb{R}^{h\times F}$ and $\bm{\psi}\in\mathbb{R}^F$ are sampled at initialization and kept fixed, and LN has no learnable parameters. The columns of $\bm{\Omega}$ are split into four groups with bandwidths $b\in\{0.5,1,2,4\}$, whose entries are drawn i.i.d.\ from $\mathcal{N}(0,1/b^2)$; $\bm{\psi}$ is drawn from $U[0,2\pi]$. Hence $\phi(\mathbf{x})^\top\phi(\mathbf{x}')$ approximates an equal-weight mixture of four RBF kernels. The router uses an independent sigmoid per region so that patches on anatomical boundaries may belong to several regions; the kernel-embedding difference captures changes in the regional appearance distribution, while the mean difference keeps the direct shift in latent space.

\paragraph{Training objectives.} The auxiliary losses below are averaged over (exam, finding) units with valid labels in the batch, and $\mathcal{L}_{gen}$ over the tokens of the target report; $\CE(\bm{\pi},y)=-\log\pi(y)$:
\begin{equation}
  \begin{aligned}
  \mathcal{L}_{state}&=\tfrac13\big[\CE(\bm{\pi}_d^-,y_d^{\pri})+\CE(\bm{\pi}_d^o,y_d^{\cur})+\CE(\bm{\pi}_d^+,y_d^{\cur})\big],\\
  \mathcal{L}_{vis}&=\tfrac12\big[\CE(\hat{\bm{\pi}}_d^{\cur},y_d^{\cur})+\CE(\hat{\bm{\pi}}_d^{\pri},y_d^{\pri})\big],\\
  \mathcal{L}_{gen}&=-\tfrac1J\textstyle\sum_{j}\log\Pr(w_j\mid w_{<j},\mathbf{M};\theta).
  \end{aligned}
  \label{eq:losses}
\end{equation}
To supervise the two directional conflict terms and the ungated comparison evidence, an auxiliary transition head predicts a three-way distribution $\bm{\nu}_d$ over $z_d$:
\begin{equation}
  \begin{aligned}
  \nu_d(0)&=\exp(-\gamma\kappa_d),\\
  \nu_d(\pm1)&=(1-\nu_d(0))\,\{\zeta_d,\ 1-\zeta_d\},\\
  \zeta_d&=\sigma\big(f_{dir}(\mathbf{e}_d^\Delta)+\log(\kappa_d^\uparrow/\kappa_d^\downarrow)\big),
  \end{aligned}
  \label{eq:prog}
\end{equation}
where $\gamma>1$ is learnable and $\zeta_d$ is the probability that a change is in the new direction (the smoothing constant inside the log is omitted); $\mathcal{L}_{prog}=\CE(\bm{\nu}_d,z_d)$. With $t_{i,r}^a\in[0,1]$ the coverage of region $r$ on patch $i$ after downsampling the CXAS mask to the patch grid, $\mathcal{L}_{anat}=\BCE(\alpha_{i,r}^a,t_{i,r}^a)$, averaged over both exams, all patches, and regions.

\paragraph{Two-stage training.} Stage 1 performs cross-modal alignment without the decoder, using only RAD-DINO's last-layer features (no disagreement memory, so the $\mathbf{u}_d$ term of \cref*{eq:unc} is 0): the joint memory $\mathbf{M}$ is averaged over tokens into an exam-level representation and aligned with CXR-BERT's global embedding of the current report by a symmetric multi-positive contrastive loss (samples of the same exam are positives), giving the objective $\mathcal{L}_{align}+\mathcal{L}_{aux}$, where $\mathcal{L}_{aux}$ is the weighted sum of the five auxiliary losses in \cref*{eq:loss}. Stage 2 loads the stage-1 weights, enables cross-layer fusion and disagreement cues, attaches the decoder, and optimizes \cref*{eq:loss}. RAD-DINO is frozen in both stages; all other modules are trained end to end.

\paragraph{Hyperparameters.} $h=768$, $D=18$ (14 CheXpert observations plus the aorta, bone/spine, hemidiaphragm, and lung-volume abnormalities of PromptMRG~\cite{jin2024promptmrg}), $L=12$, $N_x=1369$, $N_z=128$, $R=4$, $F=256$; the decoder follows the DistilGPT2 architecture. $\lambda_s=\lambda_v=\lambda_p=0.2$, $\lambda_g=\lambda_a=0.1$, label smoothing 0.05; inference uses beam search with width 3.

\section{Dataset Statistics}
\label{app:data}
\begin{table}[t]
  \centering
  \caption{\textbf{Split sizes.} MIMIC-CXR counts samples after PriorRG preprocessing. ``--'': split not used by ARBITER.}
  \label{tab:data}
  \footnotesize
  \setlength{\tabcolsep}{3pt}
  \begin{tabular}{@{}llrrr@{}}
    \toprule
    Dataset & Use & Train & Val & Test \\
    \midrule
    MIMIC-CXR & train; in-domain test & 240,197 & 2,113 & 3,852 \\
    Longitudinal-MIMIC & longitudinal test & -- & -- & 2,058 \\
    MIMIC-ABN & abnormal-report test & -- & -- & 844 \\
    IU-Xray & zero-shot external test & -- & -- & 590 \\
    \bottomrule
  \end{tabular}
\end{table}
\Cref{tab:data} gives the split sizes. All compared models are trained on MIMIC-CXR-derived training splits; ARBITER uses the MIMIC-CXR training split. MIMIC-CXR uses the official split. Longitudinal-MIMIC builds longitudinal pairs following the official implementation: each patient's exams are sorted by date, the first exam of every patient is excluded, and the immediately preceding exam serves as the prior, providing the prior image and report. The 2,058 current exams in its test set come from 266 patients, with a median of 5 exams per patient (maximum 45). MIMIC-ABN uses the processed version released by PriorRG and keeps only reports with abnormal findings; IU-Xray comes from a different institution, the Indiana Network for Patient Care~\cite{demner2016iuxray}. On both, every model uses the first image of the current exam and no history input. The MIMIC-CXR training split used by ARBITER shares no DICOM IDs (including referenced prior images) or patients with the test splits of MIMIC-CXR, Longitudinal-MIMIC, and MIMIC-ABN; IU-Xray comes from a different institution and is therefore disjoint from it.

\section{Cross-Dataset Evaluation}
\label{app:cross}
\begin{table*}[t]
  \centering
  \caption{\textbf{Remaining metrics on IU-Xray}, complementing \cref*{tab:iu} of the main paper. RG: RadGraph F1 (complete); CE14: CheXbert over 14 labels; CE5: CheXbert over five common findings (atelectasis, cardiomegaly, consolidation, edema, pleural effusion); BERTSc.: BERTScore; 1/RQ: 1/RadCliQ-v1. Bold: best; underline: second best.}
  \label{tab:cross_iu}
  \footnotesize
  \setlength{\tabcolsep}{5pt}
  \begin{tabular}{@{}lcccccccccc@{}}
    \toprule
     & B-2 & B-3 & B-4 & RG & \multicolumn{4}{c}{CE14} & \multicolumn{2}{c}{CE5 F1} \\
    \cmidrule(lr){6-9}\cmidrule(l){10-11}
    Method & & & & & macro P & macro R & micro P & micro R & macro & micro \\
    \midrule
    HERGen & \second{0.151} & 0.081 & 0.046 & 0.176 & 0.165 & \second{0.141} & 0.505 & 0.532 & \second{0.172} & \second{0.227} \\
    HC-LLM & 0.145 & \second{0.086} & \second{0.054} & \sota{0.211} & 0.120 & 0.089 & 0.397 & 0.303 & 0.080 & 0.123 \\
    Diff-RRG & 0.136 & 0.079 & 0.050 & 0.178 & 0.149 & 0.120 & 0.449 & 0.484 & 0.082 & 0.062 \\
    MARE & 0.127 & 0.074 & 0.045 & \second{0.204} & 0.157 & 0.131 & 0.483 & \second{0.540} & 0.142 & 0.214 \\
    BiOTPrompt & 0.132 & 0.071 & 0.040 & 0.158 & \second{0.228} & 0.054 & 0.339 & 0.063 & 0.138 & 0.149 \\
    TIM & 0.126 & 0.073 & 0.045 & 0.194 & 0.125 & 0.065 & \second{0.514} & 0.365 & 0.066 & 0.095 \\
    ARBITER & \sota{0.174} & \sota{0.104} & \sota{0.064} & 0.181 & \sota{0.339} & \sota{0.284} & \sota{0.537} & \sota{0.632} & \sota{0.309} & \sota{0.376} \\
    \bottomrule
  \end{tabular}
\end{table*}

\begin{table*}[t]
  \centering
  \caption{\textbf{All metrics on MIMIC-ABN.} Same inference setting as \cref*{tab:iu} of the main paper. RG: RadGraph F1 (complete); CE14: CheXbert over 14 labels; CE5: CheXbert over five common findings (atelectasis, cardiomegaly, consolidation, edema, pleural effusion); BERTSc.: BERTScore; 1/RQ: 1/RadCliQ-v1. Bold: best; underline: second best.}
  \label{tab:cross_abn}
  \footnotesize
  \setlength{\tabcolsep}{3pt}
  \begin{tabular}{@{}lccccccccccccccc@{}}
    \toprule
     & \multicolumn{4}{c}{BLEU} & & \multicolumn{3}{c}{CE14 macro} & \multicolumn{3}{c}{CE14 micro} & \multicolumn{2}{c}{CE5 F1} & & \\
    \cmidrule(lr){2-5}\cmidrule(lr){7-9}\cmidrule(lr){10-12}\cmidrule(lr){13-14}
    Method & B-1 & B-2 & B-3 & B-4 & RG & P & R & F1 & P & R & F1 & macro & micro & BERTSc. & 1/RQ \\
    \midrule
    HERGen & \second{0.258} & 0.113 & 0.060 & 0.037 & \second{0.069} & 0.293 & \second{0.205} & \second{0.205} & 0.341 & \second{0.239} & \second{0.281} & \second{0.300} & \second{0.336} & \second{0.266} & 0.571 \\
    HC-LLM & 0.208 & 0.085 & 0.039 & 0.020 & 0.048 & 0.225 & 0.097 & 0.086 & 0.210 & 0.085 & 0.121 & 0.144 & 0.168 & 0.202 & 0.519 \\
    Diff-RRG & 0.230 & 0.106 & 0.054 & 0.032 & 0.049 & 0.247 & 0.133 & 0.115 & 0.250 & 0.122 & 0.164 & 0.195 & 0.234 & 0.240 & 0.547 \\
    MARE & 0.209 & 0.090 & 0.046 & 0.028 & 0.045 & 0.225 & 0.098 & 0.070 & 0.183 & 0.078 & 0.109 & 0.104 & 0.147 & 0.210 & 0.518 \\
    BiOTPrompt & 0.257 & \second{0.129} & \second{0.073} & \second{0.047} & 0.066 & 0.292 & 0.139 & 0.159 & \second{0.421} & 0.163 & 0.234 & 0.269 & 0.316 & 0.264 & \second{0.579} \\
    TIM & 0.213 & 0.090 & 0.040 & 0.020 & 0.046 & \second{0.301} & 0.104 & 0.120 & 0.333 & 0.120 & 0.176 & 0.284 & 0.334 & 0.219 & 0.528 \\
    ARBITER & \sota{0.281} & \sota{0.169} & \sota{0.115} & \sota{0.083} & \sota{0.119} & \sota{0.360} & \sota{0.330} & \sota{0.320} & \sota{0.465} & \sota{0.410} & \sota{0.436} & \sota{0.472} & \sota{0.517} & \sota{0.329} & \sota{0.662} \\
    \bottomrule
  \end{tabular}
\end{table*}

IU-Xray serves as a zero-shot external test. MIMIC-ABN is built from MIMIC-CXR reports with abnormal findings, and we use its test split to assess how well models describe abnormalities. The inference setting is that of \cref*{tab:iu} of the main paper: ARBITER uses its MIMIC-CXR weights without fine-tuning, and every model sees only the first image of the current exam. On both datasets, CE is the CheXbert macro/micro F1 over 14 labels (CE14) and over five common findings (CE5), unlike the positive-label CE of the main paper. We also report RadGraph F1~\cite{jain2021radgraph}, BERTScore~\cite{zhang2020bertscore}, and 1/RadCliQ-v1~\cite{yu2023radcliq}. On IU-Xray (\cref{tab:cross_iu}), ARBITER is best on BLEU-2--4 and on every CE14 and CE5 entry. On MIMIC-ABN (\cref{tab:cross_abn}), ARBITER is best on all 15 metrics: CE14 micro F1 rises from 0.281 (HERGen) to 0.436 and BLEU-4 from 0.047 (BiOTPrompt) to 0.083.

\section{History-Dependence Diagnosis: Protocol and Units}
\label{app:diag}
\paragraph{No-history paths.} HERGen receives only the current image; HC-LLM drops the prior report; DDaTR disables its progression branch; Diff-RRG, MARE, BiOTPrompt, and TIM have no missing-prior path, so the current image replaces the prior image and the prior report is left empty, which is the closest approximation to a history-free input that leaves their architectures and weights unchanged. All baselines generate reports with released or reproduced weights.

\paragraph{Units.} The diagnosis covers the 2,058 test exams of Longitudinal-MIMIC (266 patients). We exclude No Finding, a summary label that is positive only when the other 13 are negative. After removing 2,282 units whose reference or prior label is uncertain, 24,472 units remain (\cref{tab:units}); 16.8\% of them change between the two exams, which is why aggregate metrics hardly reflect how the history is used. Restricted to exams without any change, HERGen and BiOTPrompt reach a micro-F1 of only 52.0\% and 46.6\%, whereas history lifts ARBITER from 56.3\% (\emph{none}) to 62.2\% (\emph{full}).

\begin{table}[t]
  \centering
  \caption{\textbf{Composition of diagnosis units}, by the binarized labels of the prior and current reference reports.}
  \label{tab:units}
  \footnotesize
  \begin{tabular}{@{}lccrr@{}}
    \toprule
    Unit type & Prior & Current & Units & Share \\
    \midrule
    Stable positive & pos. & pos. & 2,485 & 10.2\% \\
    Stable non-positive & non-pos. & non-pos. & 17,880 & 73.1\% \\
    New & non-pos. & pos. & 2,053 & 8.4\% \\
    Resolved & pos. & non-pos. & 2,054 & 8.4\% \\
    \textbf{Total} & & & \textbf{24,472} & \textbf{100\%} \\
    \bottomrule
  \end{tabular}
\end{table}

\section{Per-Finding Change Detection}
\label{app:auroc}
\Cref*{fig:mechanism}(b) of the main paper separates changed from stable units with $\kappa_d$, with a pooled AUROC of 0.880. \Cref{tab:auroc} breaks this down by finding: all 13 findings exceed 0.70, ten exceed 0.80, and the unweighted mean is 0.843. The six findings that change in fewer than 8\% of units (pneumothorax, other pleural conditions, consolidation, pneumonia, lung lesion, and fracture) range from 0.840 to 0.950, and the most frequently changing ones, lung opacity, atelectasis, and cardiomegaly, reach 0.707, 0.756, and 0.795.

\begin{table}[t]
  \centering
  \caption{\textbf{AUROC of change detection by the conflict term, per finding} (\emph{full}). Units: exams after removing uncertain labels; changed: new plus resolved. Sorted by AUROC.}
  \label{tab:auroc}
  \footnotesize
  \setlength{\tabcolsep}{4pt}
  \begin{tabular}{@{}lrrrc@{}}
    \toprule
    Finding & Units & Changed & Share & AUROC \\
    \midrule
    Pneumothorax & 2,034 & 48 & 2.4\% & 0.950 \\
    Pleural other & 2,023 & 92 & 4.5\% & 0.927 \\
    Consolidation & 1,881 & 137 & 7.3\% & 0.891 \\
    Support devices & 2,056 & 544 & 26.5\% & 0.883 \\
    Pneumonia & 1,733 & 136 & 7.8\% & 0.880 \\
    Edema & 1,742 & 336 & 19.3\% & 0.848 \\
    Lung lesion & 2,029 & 140 & 6.9\% & 0.840 \\
    Fracture & 2,042 & 116 & 5.7\% & 0.840 \\
    Pleural effusion & 1,887 & 461 & 24.4\% & 0.834 \\
    Enlarged cardiomediastinum & 1,362 & 218 & 16.0\% & 0.810 \\
    Cardiomegaly & 1,812 & 521 & 28.8\% & 0.795 \\
    Atelectasis & 1,823 & 581 & 31.9\% & 0.756 \\
    Lung opacity & 2,048 & 777 & 37.9\% & 0.707 \\
    Unweighted mean & & & & 0.843 \\
    \textbf{Pooled} & \textbf{24,472} & \textbf{4,107} & \textbf{16.8\%} & \textbf{0.880} \\
    \bottomrule
  \end{tabular}
\end{table}

\begin{table*}[!tp]
  \centering
  \caption{\textbf{Extended metrics on Longitudinal-MIMIC.} RadGraph F1~\cite{jain2021radgraph} at three matching levels; CE5: CheXbert F1 over five common findings; BERTSc.: BERTScore; SemScore~\cite{yu2023radcliq}; 1/RQ: 1/RadCliQ-v1~\cite{yu2023radcliq}; RaTE: RaTEScore~\cite{zhao2024ratescore}. History-Copy returns the prior report. Bold: best; underline: second best.}
  \label{tab:long_ext}
  \footnotesize
  \setlength{\tabcolsep}{5pt}
  \begin{tabular}{@{}lccccccccc@{}}
    \toprule
     & \multicolumn{3}{c}{RadGraph F1} & \multicolumn{2}{c}{CE5 F1} & & & & \\
    \cmidrule(lr){2-4}\cmidrule(lr){5-6}
    Method & simple & partial & complete & macro & micro & BERTSc. & SemScore & 1/RQ & RaTE \\
    \midrule
    History-Copy & 0.262 & 0.235 & \second{0.175} & 0.499 & 0.557 & \second{0.379} & 0.376 & \second{0.820} & \second{0.539} \\
    \midrule
    HERGen & 0.223 & 0.197 & 0.145 & 0.394 & 0.467 & 0.346 & 0.342 & 0.742 & 0.505 \\
    DDaTR & 0.236 & 0.212 & 0.152 & \second{0.513} & \sota{0.623} & 0.342 & \second{0.435} & 0.799 & 0.512 \\
    Diff-RRG & \second{0.265} & \second{0.236} & 0.171 & 0.458 & 0.530 & 0.352 & 0.375 & 0.789 & 0.529 \\
    HC-LLM & 0.258 & 0.231 & 0.168 & 0.409 & 0.460 & 0.350 & 0.361 & 0.774 & 0.527 \\
    MARE & 0.253 & 0.224 & 0.162 & 0.430 & 0.514 & 0.340 & 0.351 & 0.756 & 0.523 \\
    BiOTPrompt & 0.237 & 0.210 & 0.151 & 0.419 & 0.508 & 0.342 & 0.349 & 0.747 & 0.515 \\
    TIM & 0.253 & 0.227 & 0.165 & 0.463 & 0.550 & 0.328 & 0.357 & 0.748 & 0.525 \\
    ARBITER & \sota{0.333} & \sota{0.304} & \sota{0.248} & \sota{0.516} & \second{0.584} & \sota{0.475} & \sota{0.458} & \sota{1.117} & \sota{0.573} \\
    \bottomrule
  \end{tabular}
\end{table*}

\section{Anatomical Routing and Per-Finding Gating Cases}
\label{app:regions}
\begin{figure*}[!tp]
  \centering
  \includegraphics[width=0.9\linewidth]{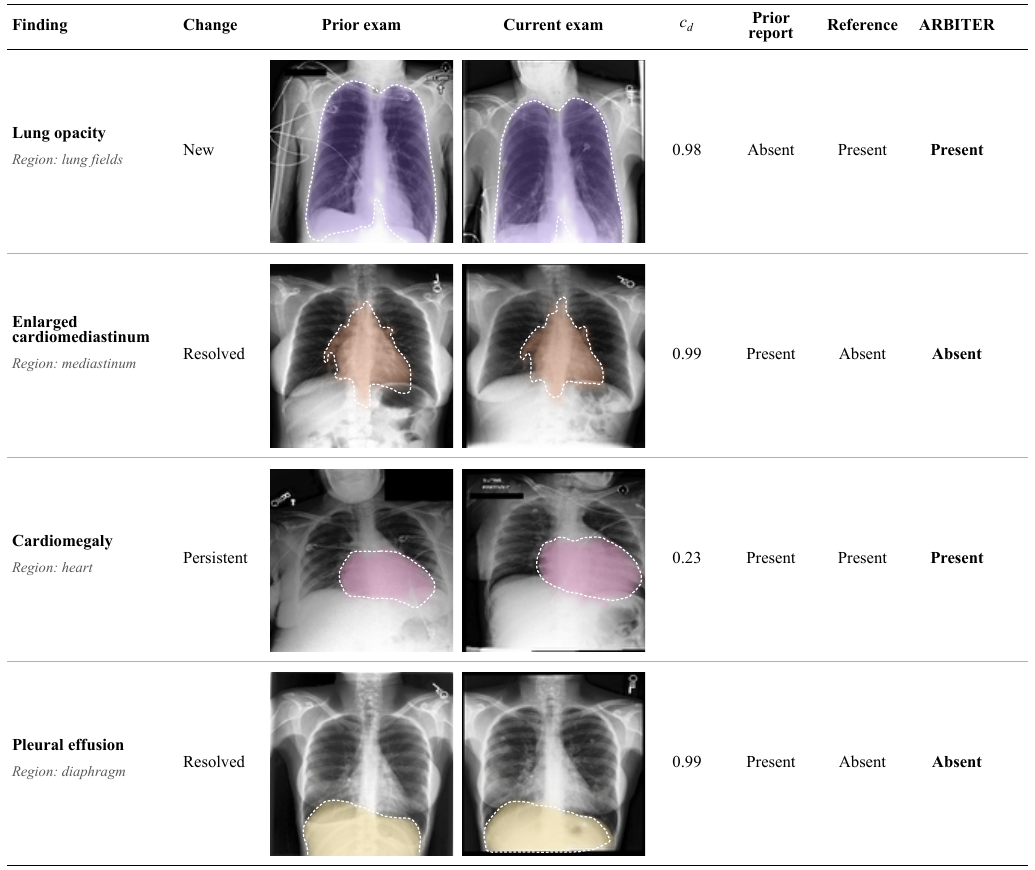}
  \caption{\textbf{Anatomical routing and per-finding gating,} one case per routing region. Colour: soft routing weights of the region associated with the target finding (lung fields, mediastinum, heart, diaphragm); white dashed line: offline CXAS mask of the same region. $c_d$: conflict gate; the last three columns give the status of the target finding in the three reports.}
  \label{fig:regions}
\end{figure*}

\Cref{fig:regions} shows four illustrative Longitudinal-MIMIC test cases, one for each routing region: a new lung opacity (lung fields), a resolved enlarged cardiomediastinum (mediastinum), persistent cardiomegaly (heart), and a resolved pleural effusion (diaphragm). For each case, the figure shows the soft routing of the region associated with the target finding on both exams, the conflict gate $c_d$, and the status of the finding in the three reports. On both exams the soft routing falls within the intended region and largely coincides with the CXAS mask. For persistent cardiomegaly the gate is 0.23, close to its floor of about 0.22, so the comparison evidence reaching the decoder is scaled down accordingly, and ARBITER keeps the cardiomegaly from the prior. For the new lung opacity, which the prior report does not describe, the gate is 0.98 and ARBITER reports the opacity. For the resolved enlarged cardiomediastinum and pleural effusion, the gate is 0.99 in both cases, the evidence passes almost unattenuated, and ARBITER correctly reports both findings as absent.

\section{Report-Level Qualitative Cases}
\label{app:cases}
\begin{figure*}[!tp]
  \centering
  \includegraphics[width=0.9\linewidth]{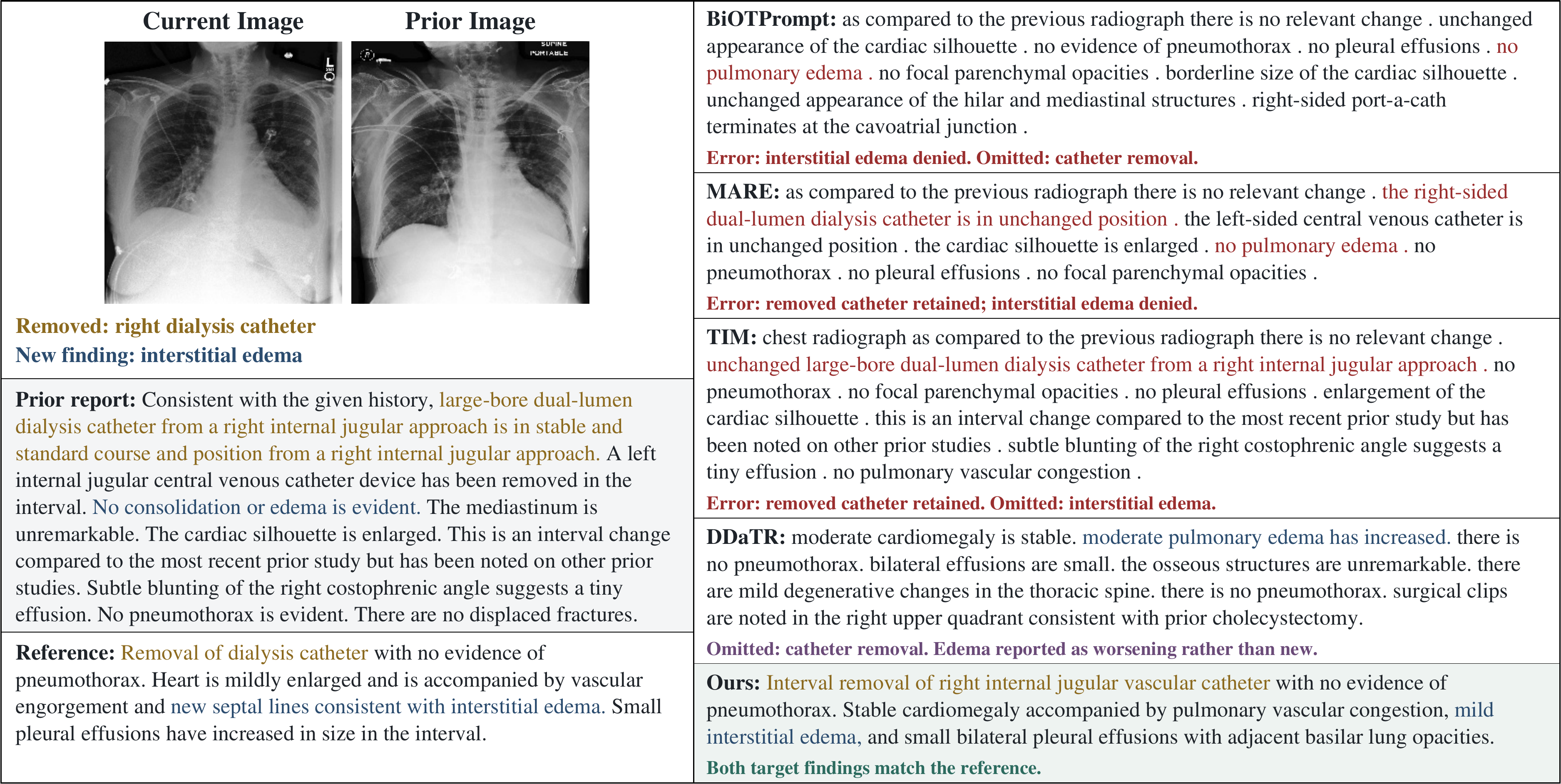}
  \caption{\textbf{New interstitial edema.} Left, shaded: the prior report, which explicitly states no edema; below it, the current reference reports new septal lines consistent with interstitial edema and removal of the dialysis catheter. Ochre: the removed dialysis catheter; navy: the new interstitial edema; red: errors that contradict the reference or carry over the prior; purple and red notes list each method's omitted and erroneous target findings. ARBITER reports both the catheter removal and the interstitial edema that the prior report had excluded.}
  \label{fig:qual_new}

  \vspace{6pt}
  \includegraphics[width=0.9\linewidth]{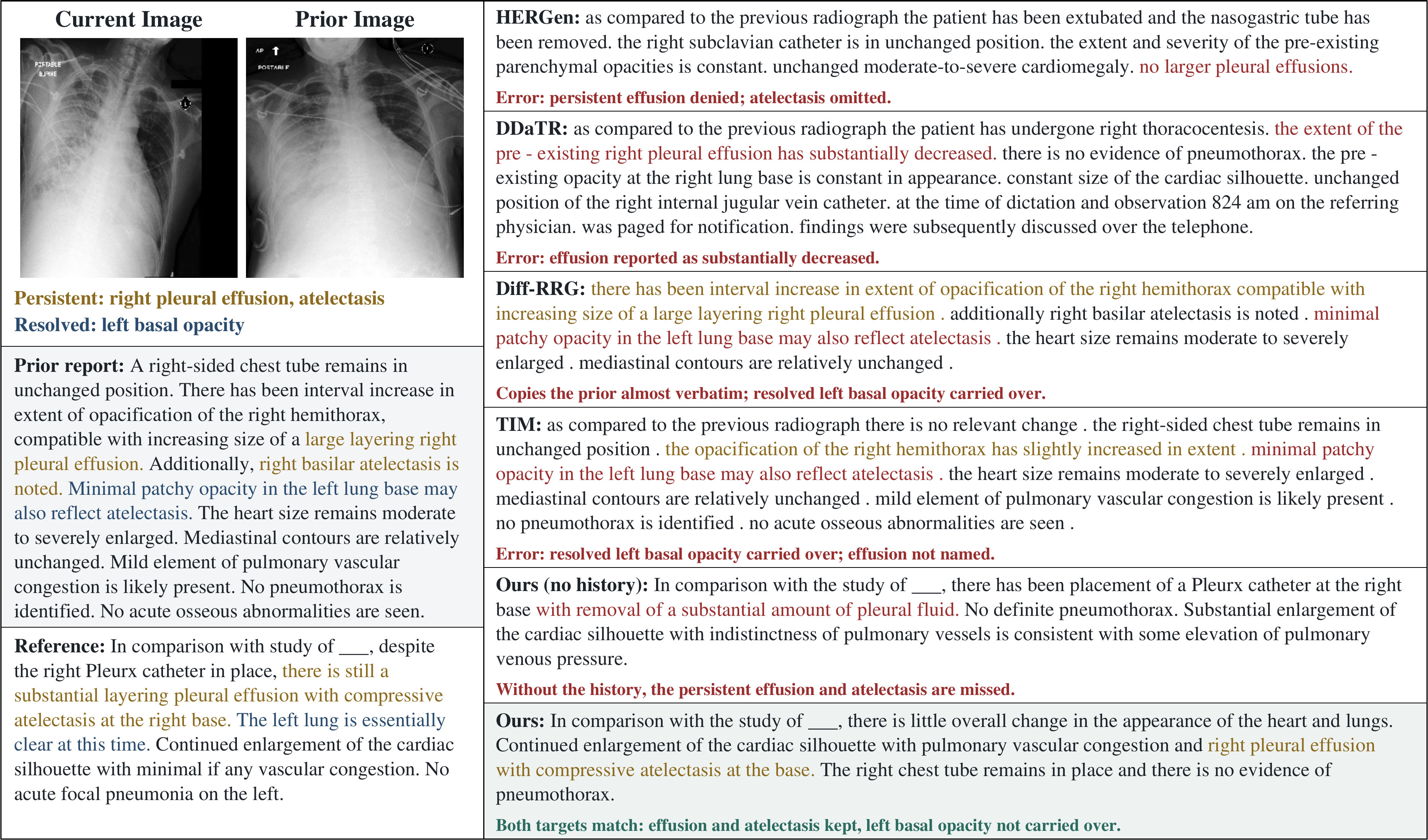}
  \caption{\textbf{Persistent right pleural effusion with a resolved left basal opacity.} Left, shaded: the prior report, which describes a large right pleural effusion with basilar atelectasis and a minimal opacity at the left lung base; below it, the current reference reports a persistent substantial right effusion with compressive atelectasis and a clear left lung. Ochre: the persistent effusion and atelectasis; navy: the resolved left basal opacity; red: statements that contradict the reference or carry over the prior; the note under each report gives its verdict on the targets. HERGen denies the effusion and DDaTR reports it as substantially decreased, whereas Diff-RRG and TIM restate the prior and carry over the left basal opacity. Without the history (\emph{none}), ARBITER assumes the fluid has been drained; with the history it keeps the effusion and atelectasis and does not carry over the resolved opacity.}
  \label{fig:qual_mixed}
\end{figure*}

\Cref*{fig:qual} of the main paper shows a resolved finding. \Cref{fig:qual_new,fig:qual_mixed} add two cases from the Longitudinal-MIMIC test set, one with a new finding and one in which persistent and resolved findings coexist; baselines use their full history inputs. Both use the colors of \cref*{fig:qual}, with the prior report (shaded) and the current reference stacked in the left column below the images; in \cref{fig:qual_mixed}, ochre marks the persistent findings and navy the resolved one.

\section{Extended Metrics on Longitudinal-MIMIC}
\label{app:radgraph}

\Cref{tab:long_ext} adds entity-, label-, and semantics-level metrics on Longitudinal-MIMIC. ARBITER is best on all three RadGraph F1 levels (complete: 0.248 vs.\ 0.175 for History-Copy), CE5 macro F1, BERTScore, SemScore, 1/RadCliQ-v1, and RaTEScore; History-Copy is second on RadGraph complete, BERTScore, 1/RadCliQ-v1, and RaTEScore.

\section{Conflict Definition and State Readout}
\label{app:conflict}
We examine three design choices of \cref*{sec:gain} on the 24,472 diagnosis units of \cref*{sec:diag} (\emph{full}), with the model outputs of \cref*{fig:mechanism} and patient-level bootstrap CIs (2,000 resamples).

\begin{table}[t]
  \centering
  \caption{\textbf{Change detection by different conflict readouts} of the same pair $(\bm{\pi}_d^-,\bm{\pi}_d^o)$. AUROC for separating changed from stable units, overall and with only new or only resolved units as positives. Last column: AUROC of $\kappa_d$ minus that of the readout (95\% CI). TV: total variation distance; JS: Jensen--Shannon divergence.}
  \label{tab:conflict}
  \footnotesize
  \setlength{\tabcolsep}{3.5pt}
  \begin{tabular}{@{}lcccc@{}}
    \toprule
    Readout & All & New & Res. & $\kappa_d$ $-$ readout \\
    \midrule
    $\kappa_d$, B/N merged (\cref*{eq:conflict}) & \sota{0.880} & \sota{0.851} & \sota{0.909} & -- \\
    $|p_d^--p_d^o|$ & 0.870 & 0.835 & 0.905 & 0.010 {\scriptsize[0.008, 0.013]} \\
    JS, four states & 0.831 & 0.784 & 0.878 & 0.049 {\scriptsize[0.044, 0.053]} \\
    TV, four states & 0.819 & 0.772 & 0.866 & 0.061 {\scriptsize[0.055, 0.066]} \\
    Hard disagreement & 0.708 & 0.670 & 0.746 & 0.172 {\scriptsize[0.166, 0.178]} \\
    \bottomrule
  \end{tabular}
\end{table}

\paragraph{Conflict definition.} \Cref*{eq:conflict} merges B and N before measuring disagreement and ignores U. \Cref{tab:conflict} compares $\kappa_d$ with four other readouts of the same two distributions: the absolute difference of the positive probabilities $|p_d^--p_d^o|$; the Jensen--Shannon divergence and the total variation distance over the four states, which keep B and N separate; and hard disagreement, which is 1 when exactly one of the two arg-max states is P. $\kappa_d$ gives the highest AUROC overall and on both new and resolved units, and every difference has a confidence interval that excludes zero. Hard disagreement is 0.172 lower, so the soft product of probabilities matters; the two four-state distances are 0.049--0.061 lower because they also count B$\leftrightarrow$N switches as disagreement.

\begin{table}[t]
  \centering
  \caption{\textbf{Gain on writing-style switches.} Units grouped by the four-state labels of the prior and current reference reports. Median $K_d$ with interquartile range.}
  \label{tab:style}
  \footnotesize
  \setlength{\tabcolsep}{4pt}
  \begin{tabular}{@{}lrcc@{}}
    \toprule
    Unit type & Units & Median $K_d$ & IQR \\
    \midrule
    Unchanged (B$\to$B, N$\to$N) & 14,870 & 0.017 & [0.003, 0.113] \\
    Style switch (B$\leftrightarrow$N) & 3,010 & 0.069 & [0.004, 0.235] \\
    New (non-P$\to$P) & 2,053 & 0.500 & [0.215, 0.855] \\
    Resolved (P$\to$non-P) & 2,054 & 0.723 & [0.429, 0.905] \\
    \bottomrule
  \end{tabular}
\end{table}

\paragraph{Writing-style switches.} Of the 17,880 stable non-positive units, 3,010 switch between not mentioned and explicitly negative across the two reports, a change of wording rather than of disease. On these units the median gain is 0.069 (\cref{tab:style}), close to units whose label does not change (0.017) and far below new (0.500) and resolved (0.723) units; $K_d$ separates true transitions from style switches with an AUROC of 0.875. Style switches still receive a slightly larger mean gain than unchanged units ($+$0.053 [0.045, 0.061]), so merging B and N in \cref*{eq:conflict} suppresses their effect rather than removing it entirely.

\begin{table}[t]
  \centering
  \caption{\textbf{What the prior and observation states encode.} Arg-max of $\bm{\pi}_d^-$ and $\bm{\pi}_d^o$ against CheXbert labels of the prior or current reference report, over the 13 findings of the 2,058 test exams. Copy: prior-report labels used as the prediction. Acc.: four-state and positive/non-positive accuracy (\%); F1: positive-class F1.}
  \label{tab:readout}
  \footnotesize
  \setlength{\tabcolsep}{4pt}
  \begin{tabular}{@{}llccc@{}}
    \toprule
    State & Labels from & 4-state acc. & Binary acc. & Pos.\ F1 \\
    \midrule
    $\bm{\pi}_d^-$ & prior report & \sota{93.5} & \sota{95.1} & \sota{0.851} \\
    \midrule
    Copy & current report & 66.1 & 83.0 & 0.522 \\
    $\bm{\pi}_d^-$ & current report & 64.6 & 83.2 & 0.488 \\
    $\bm{\pi}_d^o$ & current report & 73.1 & 86.8 & 0.602 \\
    \bottomrule
  \end{tabular}
\end{table}

\paragraph{Prior-state readout.} The arbitration compares a statement of the past with evidence of the present, which requires $\mathbf{s}_d^-$ to encode the prior report rather than a guess of the current exam. \Cref{tab:readout} confirms this: $\bm{\pi}_d^-$ reproduces the prior-report labels with 93.5\% four-state accuracy and a positive-class F1 of 0.851, whereas its agreement with the current report falls to an F1 of 0.488, close to that of simply copying the prior-report labels (0.522); $\bm{\pi}_d^o$ reaches 0.602, above both. Reconstruction is strongest for frequent findings (cardiomegaly 0.961, pleural effusion 0.949, support devices 0.920) and weaker for rare ones (lung lesion 0.417). The two sides entering \cref*{eq:conflict} thus carry distinct information: $\bm{\pi}_d^-$ behaves like the prior report, and $\bm{\pi}_d^o$ adds current evidence that the prior report does not contain.

\FloatBarrier
\end{document}